\documentclass[10pt,twocolumn,letterpaper]{article}

\usepackage[pagenumbers]{cvpr}

\usepackage{microtype}

\renewcommand{\paragraph}[1]{\vspace{.5em}\noindent\textbf{#1.}}

\usepackage{stfloats}
\usepackage{multirow}

\input{figures/preamble}

\usepackage[table]{xcolor}

\definecolor{cvprblue}{rgb}{0.21,0.49,0.74}
\usepackage[pagebackref,breaklinks,colorlinks,allcolors=cvprblue]{hyperref}
\hypersetup{
    pdftitle={Objectness-Guided Adaptive Patch Tokenization for Efficient 3D Object Detection and Tracking},
    pdfauthor={Theo Zimmermann, Markus Käppeler, Abhinav Valada}
}

\title{Objectness-Guided Adaptive Patch Tokenization for\\Efficient 3D Object Detection and Tracking}

\author{
    Theo Zimmermann\thanks{Equal contribution}\quad
    Markus Käppeler\textsuperscript{*}\quad
    Abhinav Valada\\
    University of Freiburg\\
}

\begin{document}
\maketitle
\begin{abstract}
Fast and accurate 3D object detection and tracking are essential for autonomous driving. Recent camera-based methods benefit from large pretrained vision transformers (ViTs) and high-resolution inputs, but their computational cost introduces substantial inference latency. We propose FocusFormer3D, which improves the accuracy-latency trade-off through objectness-guided adaptive tokenization. A learned objectness heatmap guides an adaptive quadtree patching scheme, allocating fine patches to object regions and coarse patches to context and background. This allocation preserves fine spatial detail around objects while reducing the number of tokens processed by the ViT. Extensive evaluations on nuScenes and Argoverse~2 show that FocusFormer3D benefits from high-resolution inputs while maintaining low inference latency, achieving competitive performance at a fraction of the computational cost of a standard ViT. Compared to state-of-the-art token compression methods, FocusFormer3D shifts the Pareto front towards faster and more accurate models.
We make the code and pretrained models available at ~\href{https://focusformer3d.cs.uni-freiburg.de}{\nolinkurl{focusformer3d.cs.uni-freiburg.de}}.
\end{abstract}

\section{Introduction}
\label{sec:intro}
\begin{figure}[t]
  \centering
  \begin{minipage}{1.0\linewidth}
  \centering
  \setlength{\apteaserimgw}{\dimexpr\linewidth-9pt\relax}

  \apteaserpanel{apgray}{apgraybg}{Standard ViT (baseline)}{One uniform $p{\times}p$ grid over the whole image}{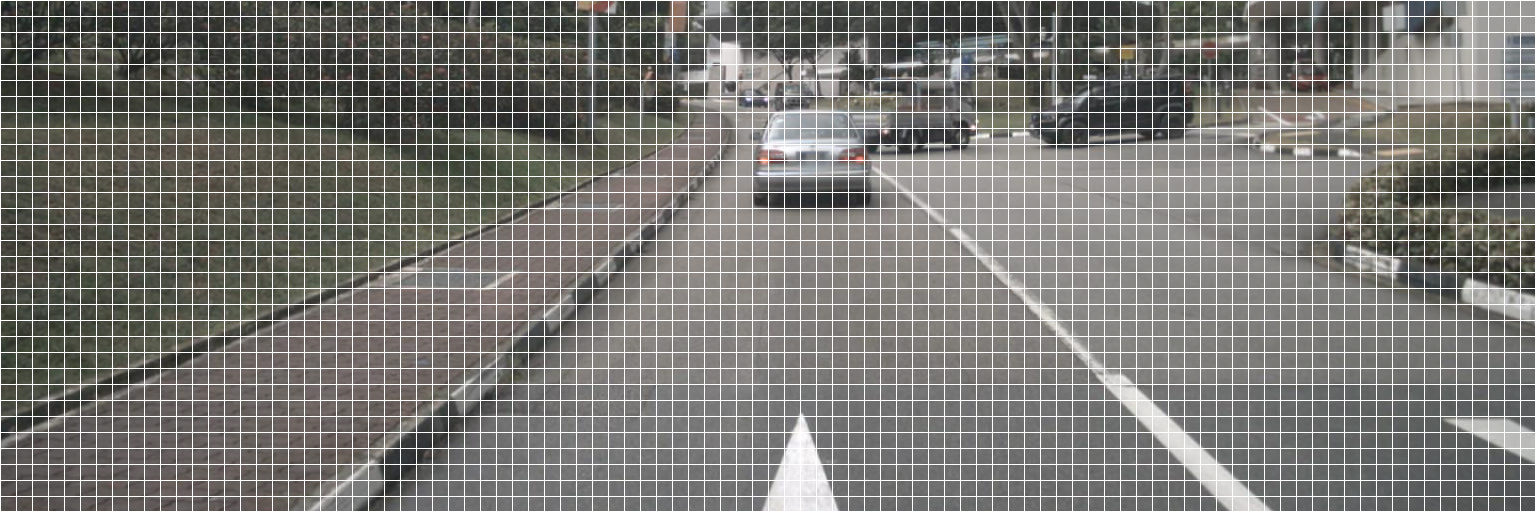}

  \vspace{3pt}

  \apteaserpanel{apblue}{apbluebg}{FocusFormer3D (ours)}{Adaptive patch sizes, guided by an objectness heatmap}{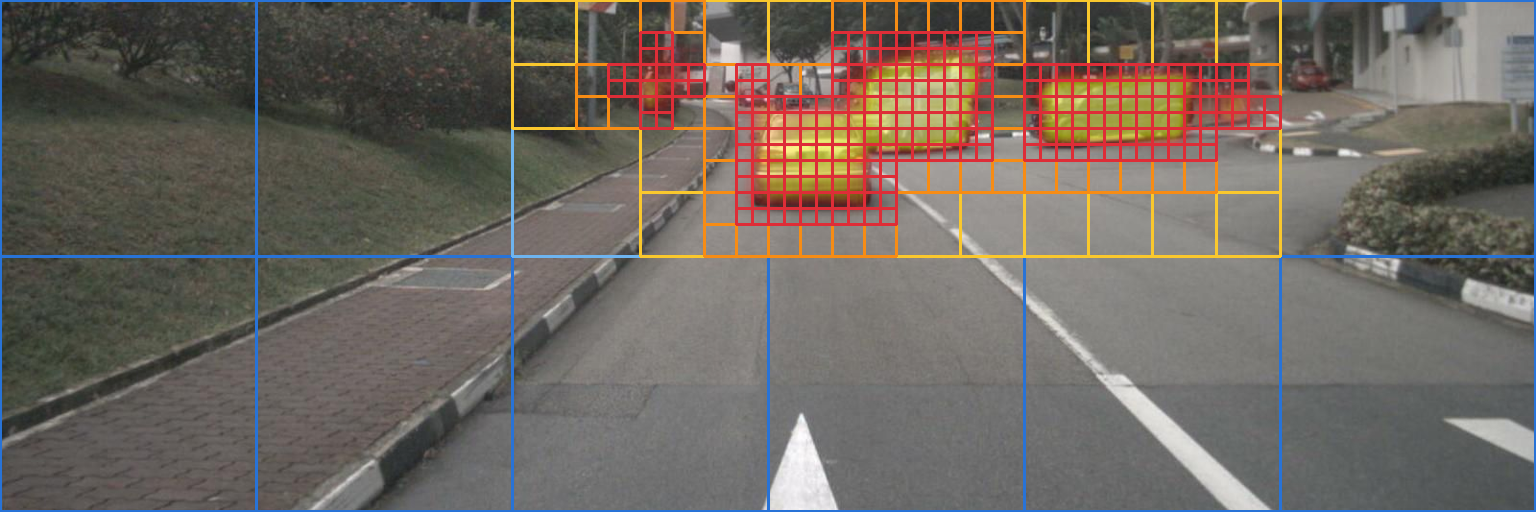}{Leaves \apleafkey\hfill Objectness \apheatbar}

  \vspace{4pt}

  \makebox[\linewidth]{\apbadge{apgreen}{apgreenbg}{$3.4\times$}{faster inference}{$756\rightarrow224$\,ms}\hfill
    \apbadge{apgreen}{apgreenbg}{$8.2\times$}{fewer tokens}{$3072\rightarrow376$}\hfill
    \apbadge{apgray}{apgraybg}{$-0.7$}{NDS}{$66.5\rightarrow65.8$}}

  \end{minipage}
  \caption{FocusFormer3D tokenizes where it matters.
  The dense grid of a standard ViT spends the same number of tokens on every region.
  Ours predicts a lightweight objectness heatmap (overlaid) and splits the image by a quadtree only where the heatmap gives large response values.
  Traffic participants are tokenized at the ViT's small native patch size, while empty road and sky collapse into coarse patches.
  The numbers are from~\cref{tab:nusc-det}.
  }
  \vspace{-0.4cm}
  \label{fig:intro}
\end{figure}

Camera-based 3D object detection and multi-object tracking provide essential scene understanding for prediction and planning in autonomous driving.
Recent methods~\cite{ji2025ropetr, kappeler2025dualViewDistill, lin2023sparse4d, jiang2024far3d, gosala2026sparse3dtrack, kappeler2026leveraging} have narrowed the performance gap to LiDAR-based methods~\cite{mohan2024progressive, lang2024point}.
Large pretrained vision transformers (ViTs), such as EVA-02~\cite{fang2024eva}, combined with high-resolution inputs, improve detection accuracy but incur substantial computational cost and inference latency.
These costs make it challenging to meet the timing and resource constraints of autonomous driving.\looseness=-1

Standard ViTs partition input images into uniformly sized patches, allocating the same spatial resolution to every image region.
Increasing the input resolution therefore increases the number of tokens processed throughout the backbone, including regions that contribute little to the downstream task. Sparse perception heads~\cite{lin2023sparse4d, sun2025sparsedrive, wang2022detr3d, kappeler2025dualViewDistill, zhu2020deformable}, however,  primarily attend to task-relevant regions, while large areas such as the sky or empty road may not require equally detailed features.
Furthermore, object sizes vary dramatically in the image plane with distance to the camera, making a uniform patch size inefficient.
An efficient backbone should therefore allocate spatial resolution according to task relevance and object scale while preserving context across the image.

\begin{figure*}[!tp]
  \centering
  \tikzset{applab/.style={font=\tiny, text=apgray, inner sep=1.6pt},
           aplead/.style={apgray!45, line width=0.3pt}}
  \pgfplotsset{
    apscatter/.style={only marks, mark size=2.2pt},
    apparetoaxis/.style={
      width=0.97\linewidth, height=7.2cm,
      ylabel={NDS (\%)},
      xlabel near ticks, ylabel near ticks,
      grid=both, grid style={apgray!20, line width=0.3pt},
      tick align=outside, tick label style={font=\footnotesize},
      label style={font=\small},
    },
  }
  \begin{subfigure}{0.49\linewidth}
    \centering
    \begin{tikzpicture}
      \begin{axis}[apparetoaxis,
        xlabel={inference time (ms), log scale},
        xmode=log, log basis x=10,
        xmin=80, xmax=2400, ymin=58.5, ymax=67.6,
        xtick={125,250,500,1000}, xticklabels={125,250,500,1000},
        ytick distance=1,
      ]
        \addplot[apgray!70, line width=1.1pt, dash pattern=on 3pt off 2pt]
          coordinates {(107.4,62.9) (223.6,65.8) (755.9,66.5)};
        \addplot[apscatter, apgray, mark=triangle*]
          coordinates {(317.0,61.2) (1309.9,62.7) (352.7,59.6) (760.7,62.5)};
        \addplot[apscatter, aporange, mark=square*]
          coordinates {(281.0,60.9) (237.2,60.5) (1051.9,62.6) (878.5,61.9)};
        \addplot[apscatter, apgreen, mark=diamond*]
          coordinates {(250.2,61.2) (194.3,60.3) (675.4,62.7) (554.4,62.4) (544.3,62.4) (282.1,59.5)};
        \addplot[apscatter, apheat, mark=pentagon*]
          coordinates {(817.7,61.1)};
        \addplot[apscatter, apblue, mark=o, mark size=2.6pt]
          coordinates {(331.3,64.2) (755.9,66.5)};
        \addplot[apscatter, apred, mark=star, mark size=4pt, line width=0.9pt]
          coordinates {(107.4,62.9) (223.6,65.8)};
        \addplot[apscatter, apred, mark=star, mark size=4pt, line width=0.9pt,
                 mark options={apred!55}]
          coordinates {(127.6,61.0) (319.2,62.5)};
        \node[applab,text=apred,anchor=north west,xshift=3pt,yshift=-2pt,align=center] at (axis cs:107.4,62.9) {\textbf{FocusFormer3D}\\384x768};
        \node[applab,text=apred,anchor=north west,xshift=3pt,yshift=-2pt,align=center] at (axis cs:223.6,65.8) {\textbf{FocusFormer3D}\\512x1536};
        \node[applab,text=apred,anchor=north,yshift=-3pt,align=center] at (axis cs:127.6,61.0) {\textbf{FocusFormer3D}\\(StreamPETR)\\384x768};
        \node[applab,text=apred,anchor=south,yshift=3pt,align=center] at (axis cs:319.2,62.5) {\textbf{FocusFormer3D}\\(StreamPETR)\\512x1536};
        \node[applab,anchor=west,xshift=4pt,align=center]           at (axis cs:331.3,64.2) {Sparse4Dv3\\384x768};
        \node[applab,anchor=west,xshift=4pt,align=center]             at (axis cs:755.9,66.5) {Sparse4Dv3\\512x1536};
        \node[applab,anchor=south,yshift=2pt,align=center]          at (axis cs:250.2,61.2) {SEPatch3D-fast\\320x800};
        \node[applab,anchor=west,align=center] at (axis cs:337,61.07) {StreamPETR\\320x800};
        \draw[aplead] (axis cs:192,60.2) -- (axis cs:166,59.62);
        \node[applab,anchor=north,align=center] at (axis cs:118,59.78) {SEPatch3D-faster\\320x800};
        \draw[aplead] (axis cs:237.2,60.42) -- (axis cs:204,59.45);
        \node[applab,anchor=north,align=center] at (axis cs:204,59.42) {ToC3D-faster\\320x800};
        \draw[aplead] (axis cs:281.0,60.9) -- (axis cs:400,60.35);
        \node[applab,anchor=west,align=center] at (axis cs:400,60.35) {ToC3D-fast\\320x800};
        \node[applab,anchor=north,yshift=-2pt,align=center]         at (axis cs:549.3,62.4) {SEPatch3D-faster\\640x1600, 512x1536};
        \node[applab,anchor=south,yshift=2pt,align=center]          at (axis cs:675.4,62.7) {SEPatch3D-fast\\640x1600};
        \node[applab,anchor=north,yshift=-3pt]                      at (axis cs:817.7,61.1) {tgGBC};
        \draw[aplead] (axis cs:878.5,61.85) -- (axis cs:950,61.15);
        \node[applab,anchor=west,align=center] at (axis cs:950,61.1) {ToC3D-faster\\800x1600};
        \draw[aplead] (axis cs:1051.9,62.5) -- (axis cs:1170,62.05);
        \node[applab,anchor=west,align=center] at (axis cs:1170,62.0) {ToC3D-fast\\800x1600};
        \node[applab,anchor=south,yshift=2pt,align=center]          at (axis cs:1309.9,62.7) {StreamPETR\\800x1600};
        \node[applab,anchor=west,xshift=4pt,align=center] at (axis cs:352.7,59.6) {StreamPETR\\384x768};
        \draw[aplead] (axis cs:290,59.42) -- (axis cs:375,59.2);
        \node[applab,anchor=north,align=center] at (axis cs:400,59.2) {SEPatch3D-faster\\384x768};
        \draw[aplead] (axis cs:775,62.6) -- (axis cs:1100,63.7);
        \node[applab,anchor=south,align=center] at (axis cs:1100,63.7) {StreamPETR\\512x1536};
      \end{axis}
    \end{tikzpicture}
    \caption{Table~\ref{tab:nusc-det}: FP32, plain attention, TF32 on.}
    \label{fig:pareto-a}
  \end{subfigure}
  \hfill
  \begin{subfigure}{0.49\linewidth}
    \centering
    \begin{tikzpicture}
      \begin{axis}[apparetoaxis,
        xlabel={inference time (ms), log scale},
        xmode=log, log basis x=10,
        xmin=80, xmax=2400, ymin=58.5, ymax=67.6,
        xtick={125,250,500,1000}, xticklabels={125,250,500,1000},
        ytick distance=1,
      ]
        \addplot[apgray!70, line width=1.1pt, dash pattern=on 3pt off 2pt]
          coordinates {(181.3,62.9) (320.1,65.8) (1091.0,66.5)};
        \addplot[apscatter, apgray, mark=triangle*]
          coordinates {(454.5,60.8)};
        \addplot[apscatter, aporange, mark=square*]
          coordinates {(400.0,60.9) (322.6,60.5)};
        \addplot[apscatter, appurple, mark=oplus, mark size=2.7pt,
                 mark options={appurple, fill=white, solid, line width=0.6pt}]
          coordinates {(370.4,61.8) (285.7,60.9) (192.3,60.7)};
        \addplot[apscatter, apblue, mark=o, mark size=2.6pt]
          coordinates {(472.6,64.2) (1091.0,66.5)};
        \addplot[apscatter, apred, mark=star, mark size=4pt, line width=0.9pt]
          coordinates {(181.3,62.9) (320.1,65.8)};
        \node[applab,text=apred,anchor=west,xshift=4pt,align=center] at (axis cs:181.3,62.9) {\textbf{FocusFormer3D}\\384x768};
        \node[applab,text=apred,anchor=north west,xshift=3pt,yshift=-2pt,align=center] at (axis cs:320.1,65.8) {\textbf{FocusFormer3D}\\512x1536};
        \node[applab,anchor=west,xshift=4pt,align=center]            at (axis cs:472.6,64.2) {Sparse4Dv3\\384x768};
        \node[applab,anchor=west,xshift=4pt,align=center]            at (axis cs:1091.0,66.5) {Sparse4Dv3\\512x1536};
        \node[applab,anchor=south,yshift=2pt,align=center]         at (axis cs:370.4,61.8) {SToRe3D-1/2\\320x800};
        \node[applab,anchor=north,yshift=-3pt,align=center]        at (axis cs:192.3,60.7) {SToRe3D-1/10\\320x800};
        \node[applab,anchor=west,xshift=4pt,align=center]                  at (axis cs:454.5,60.8) {RepDETR3D\\320x800};
        \draw[aplead] (axis cs:410,60.98) -- (axis cs:540,61.4);
        \node[applab,anchor=south,align=center] at (axis cs:600,61.4) {ToC3D-fast\\320x800};
        \draw[aplead] (axis cs:285.7,61.05) -- (axis cs:262,61.6);
        \node[applab,anchor=east,align=center] at (axis cs:262,61.75) {SToRe3D-1/3\\320x800};
        \draw[aplead] (axis cs:330,60.42) -- (axis cs:420,59.95);
        \node[applab,anchor=north,align=center] at (axis cs:420,59.93) {ToC3D-faster\\320x800};
      \end{axis}
    \end{tikzpicture}
    \caption{Table~\ref{tab:store3d}: SToRe3D~\cite{papais2026store3d} policy (TF32 off, profiler).}
    \label{fig:pareto-b}
  \end{subfigure}
  \caption{Accuracy-speed Pareto view on the nuScenes validation set. FocusFormer3D shifts the Pareto frontier upward and to the left, achieving better accuracy with lower latency than previous state-of-the-art methods. Numbers are from \cref{tab:nusc-det} and~\cref{tab:store3d}.}
  \vspace{-0.3cm}
  \label{fig:pareto}
\end{figure*}
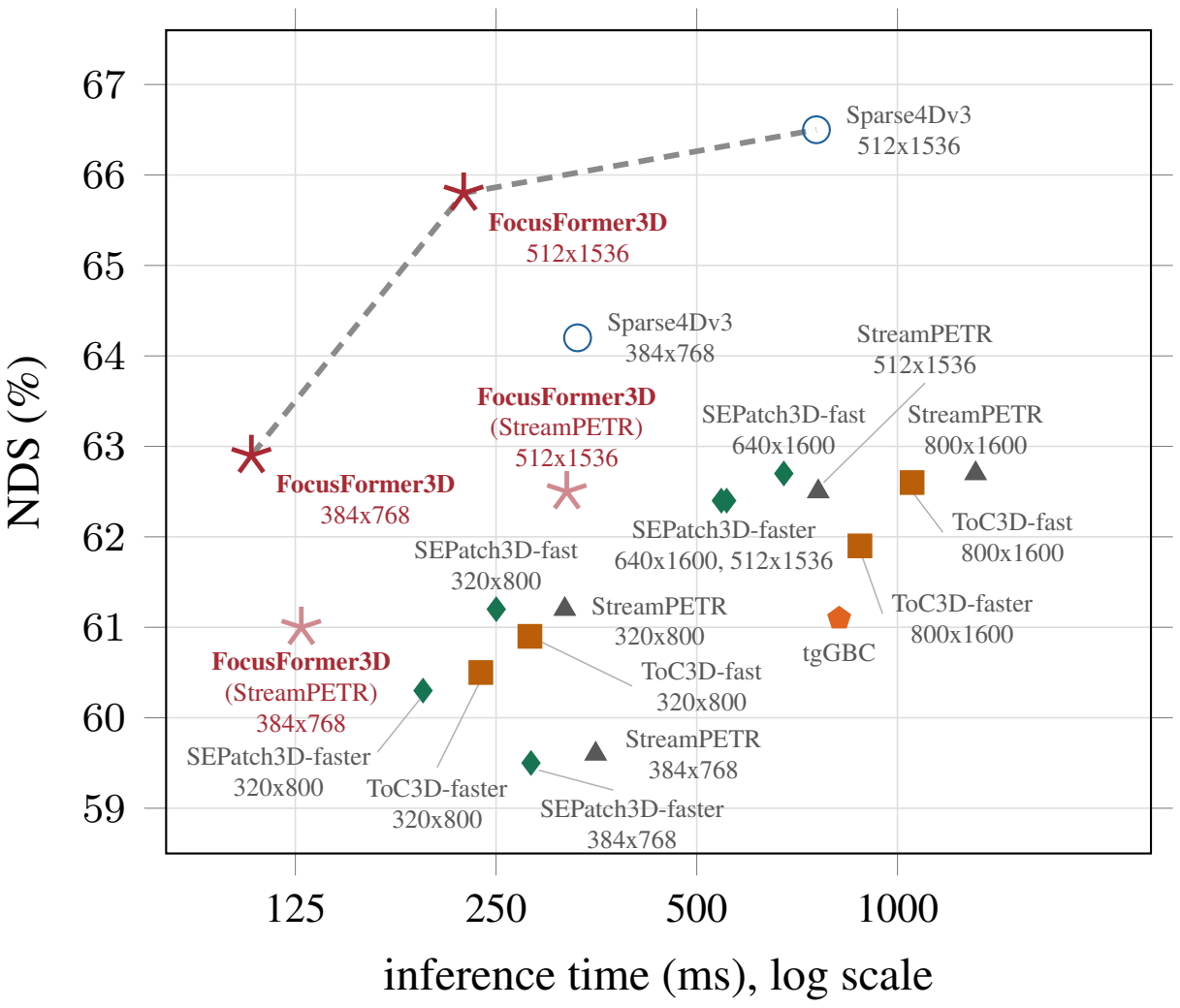
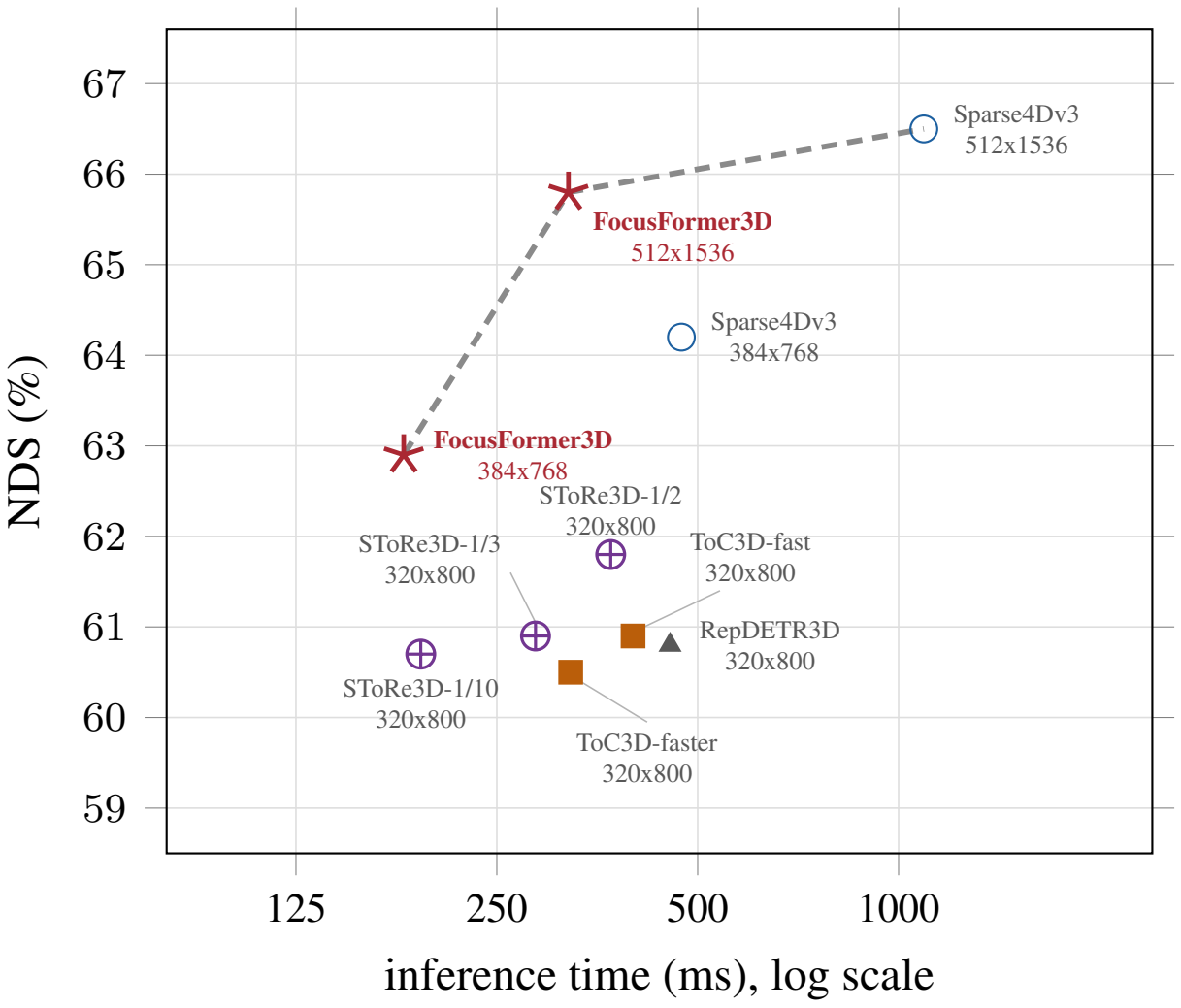

Adaptive patch tokenization methods~\cite{havtorn2023msvit, chen2023cfVit, ronen2023quadformer, zhang2023mgVit} address this inefficiency by starting with coarse patches and selectively refining informative regions.
Initially designed for 2D vision tasks, their allocation criteria do not explicitly account for object depth or the requirements of 3D detection.
For example, APT~\cite{choudhury2025apt} uses image entropy to guide quadtree splitting.
Although effective for images with homogeneous backgrounds, this criterion does not reliably identify task-relevant regions in cluttered driving scenes~(\cref{fig:qt-splits,tab:ablation}).
For 3D detection, SEPatch3D~\cite{ji2026sePatch3d} selects the patch size only globally per frame, limiting its ability to accommodate spatial variations in object scale.
Token pruning methods~\cite{bergner2025tokenCropr, zhang2024toc3d, papais2026store3d} retain a single fixed patch size and instead reduce the number of active tokens or the computation allocated on them.

We propose FocusFormer3D, which adapts patch sizes locally for efficient camera-based 3D object detection and tracking.
A learned, depth-weighted objectness heatmap guides quadtree splitting, allocating fine patches to regions likely to contain small or distant objects and coarser patches to nearby objects and background~(\cref{fig:intro}).
This allocation reduces computation throughout the ViT while preserving fine features in relevant regions and context across the entire image.
We further avoid redundant computation when reconstructing the dense multi-scale features required by existing perception heads.

To summarize, our main contributions are:
\begin{itemize}
    \item An objectness-guided adaptive tokenization method for efficient 3D object detection and tracking, with depth-aware patch allocation and a hard token budget that limits worst-case latency.
    \item An efficient reconstruction of the dense feature pyramid from mixed-size quadtree tokens that is mathematically equivalent to a Simple Feature Pyramid Network (SimFPN)~\cite{li2022vitDet} but reduces its latency by $59.9\%$.
    \item Extensive evaluations on nuScenes~\cite{caesar2020nuscenes} and Argoverse~2~\cite{wilson2023argoverse}, including Sparse4Dv3- and StreamPETR-based variants, demonstrate a better accuracy-latency trade-off than prior state-of-the-art token compression methods~(\cref{fig:pareto}).
   Compared to the uniform high-resolution Sparse4Dv3~\cite{lin2023sparse4d} baseline on nuScenes, FocusFormer3D reduces the token count by $8.2\times$, yielding a $3.4\times$ speedup at the cost of only $0.7$ NDS, while enabling accurate, efficient far-range detection.
   \item We publicly release the code and trained models at ~\href{https://focusformer3d.cs.uni-freiburg.de}{\nolinkurl{focusformer3d.cs.uni-freiburg.de}}. 
\end{itemize}

\section{Related Work}

{\parskip=2pt
\noindent\textbf{Vision Transformers.}
ViTs~\cite{dosovitskiy2020vit} represent an image as a sequence of uniformly sized patch tokens and are the state-of-the-art architecture for many vision tasks~\cite{lin2023sparse4d, carion2026sam, wang2026vggt}.
Since transformers process sequences of varying length, they are flexible with respect to image and patch sizes.
Large pretrained vision foundation models such as EVA-02~\cite{fang2024eva} and DINOv3~\cite{simeoni2025dinov3} provide strong general-purpose representations that transfer well to downstream tasks, including 3D object detection.
We build on EVA-02, following the state-of-the-art 3D detectors~\cite{lin2023sparse4d,kappeler2025dualViewDistill,zhang2024toc3d, ji2026sePatch3d, papais2026store3d, jiang2024far3d}, allowing a direct comparison to their reported results.
Following ViTDet~\cite{li2022vitDet}, these detectors replace most attention layers with windowed attention to save computational cost while retaining global attention in selected blocks, and generate multi-scale features from the ViT output with a SimFPN.}

{\parskip=2pt
\noindent\textbf{Adaptive Patch Sizes.}
CF-ViT~\cite{chen2023cfVit} and MG-ViT~\cite{zhang2023mgVit} follow a coarse-to-fine strategy for image classification.
Both methods first process the image at a coarse patch size and identify and split informative patches further only if the initial prediction has low confidence, requiring additional forward passes.
Quadformer~\cite{ronen2023quadformer} constructs a quadtree over the image by splitting nodes based on a feature-based score.
MSViT~\cite{havtorn2023msvit} predicts per patch whether to split it into four half-size patches, but supports only two granularities and targets classification and segmentation.
ARTA~\cite{hagerman2026arta} iteratively splits coarse patches based on a predicted semantic boundary score, but targets semantic segmentation and requires dense class labels to supervise its allocator.
APT~\cite{choudhury2025apt} adaptively assigns patch sizes based on the entropy of pixel intensities.
It recursively splits quadtree patches into four whenever their entropy exceeds a threshold.
However, entropy measures visual complexity rather than task relevance. In cluttered driving scenes, it can allocate fine patches to textured backgrounds while under-resolving traffic participants.

More closely related to our work, SEPatch3D~\cite{ji2026sePatch3d} targets 3D object detection. It compresses tokens by selecting a larger frame-wide patch size from two similar values (\eg, 18 and 20 pixels for its low-resolution faster variant), guided by the previous frame's query depths and their temporal evolution.
The patch size thus adapts to the scene depth but is shared across the entire frame.
Its ablation attributes the latency reduction primarily to this selection: $40.3\%$ alone versus $38.7\%$ for the full model, with a $2.4$-point NDS loss before refinement.
Cross-granularity attention recovers most of this loss by enriching coarse tokens with fine $16{\times}16$ patch tokens, selecting regions whose entropy on temporally enhanced features exceeds the scene average.
In contrast, we vary patch size \emph{locally} within each frame using a quadtree whose splits are guided by a learned objectness heatmap rather than entropy.}

{\parskip=2pt
\noindent\textbf{Token Pruning.}
Token pruning~\cite{bergner2025tokenCropr, zhang2024toc3d, papais2026store3d, yin2022vit, choudhury2024don, rao2021dynamicvit} improves efficiency by selectively excluding uninformative tokens from subsequent transformer blocks.
Token Cropr~\cite{bergner2025tokenCropr} progressively prunes tokens between ViT blocks with supervision from multiple auxiliary heads and reinserts pruned tokens before the last block for dense tasks, achieving roughly $2\times$ speedup in semantic segmentation and 2D object detection.
ToC3D~\cite{zhang2024toc3d} exploits the temporal context of multi-view 3D detectors by propagating object queries from the previous frame to the current frame using ego-motion and learned motion conditioning. The propagated queries attend to the image tokens, yielding per-token foreground importance scores, which ToC3D uses to select the top-$k$ tokens.
The remaining tokens bypass the ViT blocks and are aggregated into an importance-weighted \emph{bridge} token that is processed alongside the selected tokens, preserving their information at negligible cost.
SToRe3D~\cite{papais2026store3d} scores both patch tokens and 3D object queries with mutual 2D-3D relevance heads, processing high-relevance features while storing the remainder for later reactivation. It supports detection-aligned supervision for foreground objects and planning-aligned supervision based on future interaction corridors in bird's-eye view.}

\section{Method}
\begin{figure*}[t]
  \centering
  \def\apbadgescale{2}
  \resizebox{\textwidth}{!}{\begin{tikzpicture}[apfigtext=\apfontone,
                      apbox/.append style={minimum width=2.7cm,
                        minimum height=1.8cm, text width=2.52cm}]
    \apdeck{0}{-2.49}\apexcard{0}{-2.49}
    \node[aplabel,anchor=north,text width=3.6cm] at (2.1075,-2.57)
      {Surround-View Images};

    \draw[apgroup] (4.915,1.45) rectangle (9.63,-5.60);
    \node[anchor=north,align=center,text width=4.6cm,font=\apfontone\bfseries]
      at (7.2725,1.35) {Heatmap Regression};
    \apdiabolo{7.2725}{-0.90}
    \node[align=center,text width=2.35cm,inner sep=0] at (7.2725,-0.90)
      {Heatmap\\Network};
    \apdeck{5.165}{-4.84}\apexheatcard{5.165}{-4.84}
    \node[aplabel,anchor=north,text width=3.6cm] at (7.2725,-4.92) {Heatmaps};
    \draw[apflow] (4.215,-0.90) -- (5.9725,-0.90);
    \draw[apflow] (7.2725,-1.80) -- (7.2725,-2.35);

    \draw[apgroup] (10.23,1.45) rectangle (14.945,-11.88);
    \node[anchor=north,align=center,text width=4.6cm,font=\apfontone\bfseries]
      at (12.5875,1.35) {Quadtree Splitting};
    \node[apfree,apbox] (spl) at (12.5875,-0.90) {Split Test at Level $\ell$};
    \apdeck{10.48}{-4.84}\apexcard{10.48}{-4.84}\apexsplit{10.48}{-4.84}
    \node[aplabel,anchor=north,text width=4.0cm] at (12.5875,-4.92)
      {Quadtree Leaves};
    \draw[apflow] (2.1075,0) -- (2.1075,0.45) -- (12.5875,0.45)
      -- (12.5875,0);
    \draw[apflow] (9.38,-3.595) -- (9.88,-3.595) -- (9.88,-0.90)
      -- (11.2375,-0.90);
    \draw[apflow] (12.5875,-1.80) -- (12.5875,-2.35);
    \draw[apflow] (12.5875,-5.85) -- (12.5875,-6.28);
    \node[apfree,apbox] (res) at (12.5875,-7.18) {Resize to $p{\times}p$};
    \draw[apflow] (12.5875,-8.08) -- (12.5875,-8.63);
    \apdeck{10.48}{-11.12}\apexpatchcard{10.48}{-11.12}
    \node[aplabel,anchor=north,text width=3.6cm] at (12.5875,-11.20)
      {Resized Patches};

    \draw[apgroup] (15.545,1.45) rectangle (18.745,-8.20);
    \node[anchor=north,align=center,text width=3.0cm,font=\apfontone\bfseries]
      at (17.145,1.35) {ViT};
    \node[apmod,apbox] (emb) at (17.145,-0.90) {Embedding and Packing};
    \draw[apflow] (14.695,-9.875) -- (15.195,-9.875) -- (15.195,-0.90)
      -- (15.795,-0.90);
    \draw[apflow] (17.145,-1.80) -- (17.145,-2.35);
    \fill[apgraybg] (16.225,-2.55) rectangle (17.025,-2.35);
    \fill[apgraybg] (17.265,-2.55) rectangle (18.065,-2.35);
    \foreach \i in {1,2,3}{
      \draw[apgray,line width=0.3pt] ({16.225+0.2*\i},-2.55)
        -- ({16.225+0.2*\i},-2.35);
      \draw[apgray,line width=0.3pt] ({17.265+0.2*\i},-2.55)
        -- ({17.265+0.2*\i},-2.35);}
    \draw[apgray,line width=0.3pt] (17.025,-2.55) -- (16.225,-2.55)
      -- (16.225,-2.35) -- (17.025,-2.35);
    \draw[apgray,line width=0.3pt] (17.265,-2.55) -- (18.065,-2.55)
      -- (18.065,-2.35) -- (17.265,-2.35);
    \foreach \dx in {-0.06,0,0.06}{
      \fill[apgray!70] ({17.145+\dx},-2.45) circle (0.026);}
    \node[aplabel,anchor=north,text width=1.6cm] at (17.145,-2.60)
      {Packed Tokens};
    \draw[apflow] (17.145,-3.78) -- (17.145,-4.30);
    \node[apmod,apbox] (vit) at (17.145,-5.20) {EVA-02 ViT Blocks};
    \draw[apflow] (17.145,-6.10) -- (17.145,-6.65);
    \fill[apgraybg] (16.225,-6.85) rectangle (17.025,-6.65);
    \fill[apgraybg] (17.265,-6.85) rectangle (18.065,-6.65);
    \foreach \i in {1,2,3}{
      \draw[apgray,line width=0.3pt] ({16.225+0.2*\i},-6.85)
        -- ({16.225+0.2*\i},-6.65);
      \draw[apgray,line width=0.3pt] ({17.265+0.2*\i},-6.85)
        -- ({17.265+0.2*\i},-6.65);}
    \draw[apgray,line width=0.3pt] (17.025,-6.85) -- (16.225,-6.85)
      -- (16.225,-6.65) -- (17.025,-6.65);
    \draw[apgray,line width=0.3pt] (17.265,-6.85) -- (18.065,-6.85)
      -- (18.065,-6.65) -- (17.265,-6.65);
    \foreach \dx in {-0.06,0,0.06}{
      \fill[apgray!70] ({17.145+\dx},-6.75) circle (0.026);}
    \node[aplabel,anchor=north,text width=1.6cm] at (17.145,-6.90)
      {Output Tokens};

    \draw[apgroup] (19.345,1.45) rectangle (27.36,-11.88);
    \node[anchor=north,align=center,text width=4.6cm,font=\apfontone\bfseries]
      at (23.3525,1.35) {Reconstruction};
    \draw[apflow] (18.065,-6.75) -- (19.06,-6.75) -- (19.06,-0.90)
      -- (19.595,-0.90);
    \node[apmod,apbox] (neck) at (20.945,-0.90) {Token Neck};
    \draw[apflow] (20.945,-1.80) -- (20.945,-3.77);
    \foreach \cw [count=\k from 0] in {0.1,0.133333,0.2,0.4}{
      \pgfmathsetmacro{\apyt}{-3.77-0.32*\k}
      \pgfmathsetmacro{\apyb}{\apyt-0.2}
      \pgfmathtruncatemacro{\apn}{round(0.8/\cw)-1}
      \fill[apgraybg] (20.025,\apyb) rectangle (20.825,\apyt);
      \fill[apgraybg] (21.065,\apyb) rectangle (21.865,\apyt);
      \foreach \i in {1,...,\apn}{
        \draw[apgray,line width=0.3pt] ({20.025+\cw*\i},\apyb)
          -- ({20.025+\cw*\i},\apyt);
        \draw[apgray,line width=0.3pt] ({21.065+\cw*\i},\apyb)
          -- ({21.065+\cw*\i},\apyt);}
      \draw[apgray,line width=0.3pt] (20.825,\apyb) -- (20.025,\apyb)
        -- (20.025,\apyt) -- (20.825,\apyt);
      \draw[apgray,line width=0.3pt] (21.065,\apyb) -- (21.865,\apyb)
        -- (21.865,\apyt) -- (21.065,\apyt);
      \foreach \dx in {-0.06,0,0.06}{
        \fill[apgray!70] ({20.945+\dx},{\apyt-0.1}) circle (0.026);}}
    \node[aplabel,anchor=north,text width=2.3cm] at (20.945,-5.01)
      {Per-Stride Tokens};
    \draw[apgray,line width=0.55pt,decorate,
          decoration={brace,amplitude=0.08cm}]
      (21.94,-3.77) -- (21.94,-4.93);
    \draw[apflow] (22.08,-4.35) -- (22.53,-4.35);
    \apdeck{22.895}{-2.49}\apexlayout{22.895}{-2.49}
    \node[aplabel,anchor=north,text width=3.0cm] at (25.0025,-2.57)
      {Leaf Layout};
    \draw[apflow] (13.9375,-0.90) -- (14.30,-0.90) -- (14.30,0.45)
      -- (25.0025,0.45) -- (25.0025,0);
    \draw[apflow] (25.0025,-3.00) -- (25.0025,-3.45);
    \node[apfree,apbox,minimum width=4.58cm] (rec)
      at (24.82,-4.35) {Scatter to Each Stride};
    \draw[apgray,line width=0.55pt] (25.0025,-5.25) -- (25.0025,-5.95);
    \draw[apflow] (25.0025,-5.95) -- (22.4975,-5.95) -- (22.4975,-6.75);
    \draw[apflow] (25.0025,-5.95) -- (26.05875,-5.95) -- (26.05875,-7.56375);
    \foreach \x in {19.75,19.90,20.05}{
      \fill[apgray!70] (\x,-8.3775) circle (0.04);}
    \apdeck{20.39}{-9.24}\apexfeatmap{20.39}{-9.24}
    \begin{scope}[shift={(25.005,-8.80875)},scale=0.5]
      \apdeck{0}{0}\apexfeatmapcoarse{0}{0}
    \end{scope}
    \node[aplabel,anchor=north,text width=3.2cm] at (23.3525,-9.34)
      {Dense Feature Pyramids};
    \draw[apflow] (21.55,-9.24) -- (21.55,-10.70);
    \draw[apflow] (26.05875,-8.80875) -- (26.05875,-10.70);
    \node[apmod,apbox,minimum width=7.515cm,minimum height=0.9cm,
          text width=7.3cm] (mix)
      at (23.3525,-11.15) {$3{\times}3$ Conv per Stride};

    \draw[apflow] (27.11,-11.15) -- (27.785,-11.15) -- (27.785,-0.90)
      -- (28.31,-0.90);
    \node[apmod,apbox] (head) at (29.66,-0.90) {Sparse4Dv3 Head};
    \draw[apflow] (29.66,-1.80) -- (29.66,-2.35);
    \begin{scope}[shift={(3.30,2.35)}]
    \fill[apgraybg] (24.91,-7.60) rectangle (27.81,-4.70);
    \foreach \br in {0.3625,0.7250,1.0875}{
      \draw[apgray!40,line width=0.25pt] (26.36,-6.15) circle (\br);}
    \fill[apgray!70] (26.36,-6.040) -- (26.295,-6.260)
      -- (26.425,-6.260) -- cycle;
    \foreach \bx/\by/\bvx/\bvy/\bc in {26.379/-6.457/-0.0001/-0.0446/apblue,
                                       26.456/-5.515/-0.1217/0.0211/apblue,
                                       26.716/-5.425/0.0944/-0.0292/apblue,
                                       26.355/-6.869/0.0066/-0.0607/apgreen,
                                       26.265/-5.033/0.0211/-0.0800/aporange,
                                       27.196/-5.532/0.0930/-0.0217/apgreen}{
      \foreach \k in {1,2,3}{
        \fill[\bc!45] ({\bx+\bvx*\k},{\by+\bvy*\k}) circle (0.024);}}
    \foreach \bx/\by/\ba/\bl/\bw/\bc in {26.379/-6.457/90.4/0.085/0.037/apblue,
                                         26.563/-6.428/-7.9/0.012/0.012/apgray,
                                         26.528/-6.521/-92.6/0.084/0.039/appurple,
                                         26.600/-6.355/-22.4/0.009/0.009/apgray,
                                         26.456/-5.515/-9.9/0.094/0.038/apblue,
                                         26.716/-5.425/163.0/0.090/0.038/apblue,
                                         26.355/-6.869/96.1/0.163/0.050/apgreen,
                                         25.782/-7.250/75.1/0.082/0.035/apblue,
                                         26.265/-5.033/113.0/0.251/0.058/aporange,
                                         27.196/-5.532/164.9/0.134/0.048/apgreen}{
      \draw[\bc,line width=0.5pt,fill=white,
            rotate around={\ba:(\bx,\by)}]
        ({\bx-\bl},{\by-\bw}) rectangle ({\bx+\bl},{\by+\bw});}
    \draw[apgray,line width=0.6pt] (24.91,-7.60) rectangle (27.81,-4.70);
    \node[aplabel,anchor=north,text width=2.8cm] at (26.36,-7.68)
      {3D Boxes and Tracks};
    \end{scope}

    \node[anchor=north west,align=left] at (0.60,-6.60) {\apkey{}{apgreen}{apgreenbg}~Trainable Module \\[2pt]
      \apkey{}{apblue}{apbluebg}~Frozen Module (\apsnow) \\[2pt]
      \apkey{}{apyellow}{apyellowbg}~Module Without Parameters (\apnopar) \\[2pt]
      \apkey{rounded corners=1pt}{apgray}{apgraybg}~Tensor};
  \end{tikzpicture}}
  \caption{Overview of our proposed FocusFormer3D architecture. Our frozen, pretrained objectness heatmap network runs on the
    images and predicts an objectness heatmap per image. We split the input images into patches using a quadtree, whose split criterion is the maximum over the heatmap.
    All quadtree leaves are resized to the ViT's native patch size, embedded by the pretrained patch-embedding and packed into a token sequence. The sequence passes through the ViT and our Token Neck module generates a multi-scale token sequence. Based on the quadtree layout, the tokens are scattered onto a dense feature pyramid that is fed into the detection and tracking head.}
  \vspace{-0.3cm}
  \label{fig:arch}
\end{figure*}
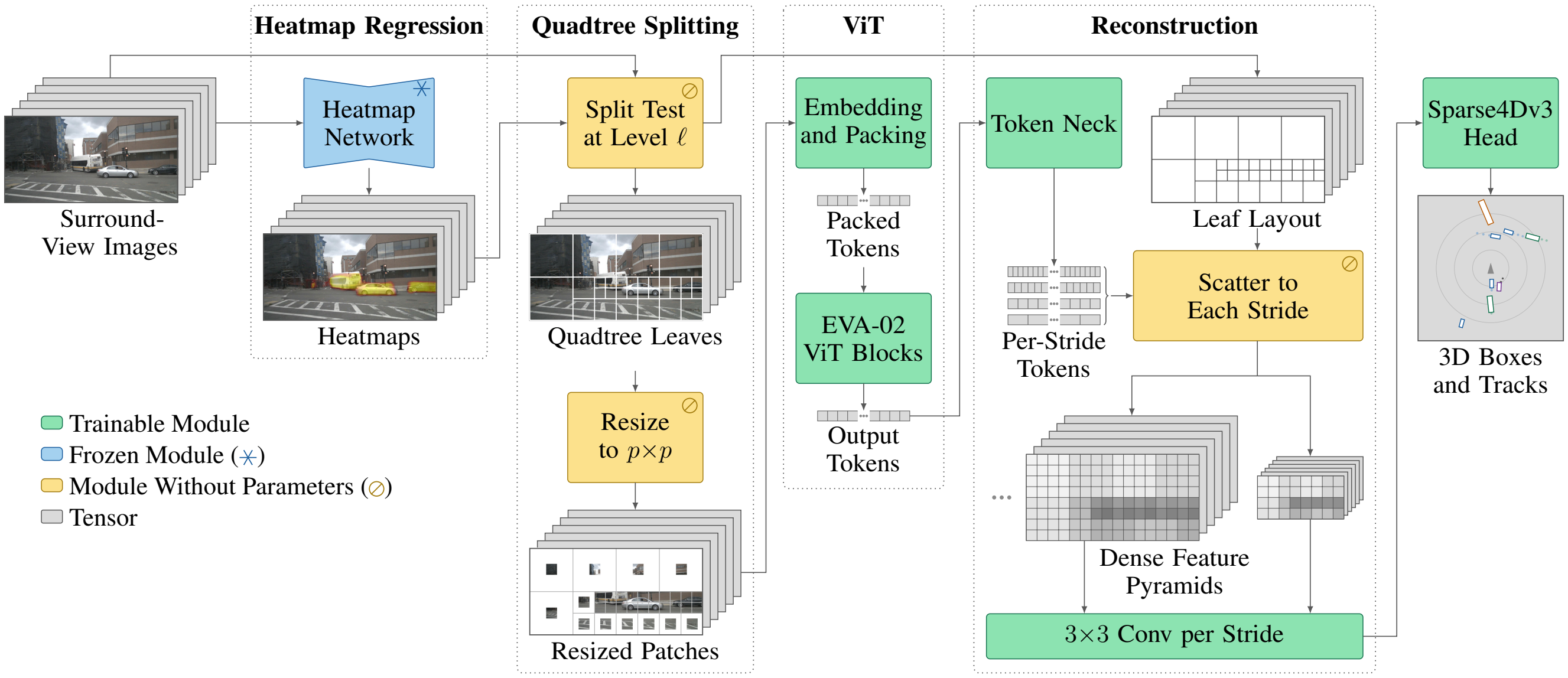

We propose FocusFormer3D, an efficient model for 3D object detection and tracking that adapts patch sizes to image content, allocating fine patches to object regions and coarse patches to the background (\cref{fig:arch}).
First, we predict an objectness heatmap for each input image.
Subsequently, our Quadtree Splitting module uses this heatmap as a split criterion to slice the input images into differently sized leaf patches.
After resizing, this results in a patch sequence of variable length per image at the ViT's native patch resolution.
The patches are embedded and sequence-packed before they pass the ViT blocks.
Finally, we reconstruct multi-scale features from the packed token sequence.

{\parskip=2pt
\noindent\textbf{Heatmap Regression.}
To focus token allocation on important parts of the images, we predict a class-agnostic objectness heatmap as the first stage of our detector.
For this, we use an efficient convolutional encoder-decoder network.
As the encoder, we use the Spatial Prior Module of the ViT-Adapter~\cite{chen2022vitAdapter}.
It produces a four-level feature pyramid at strides $4$-$32$, which we then reduce to 128 channels using $1{\times}1$ lateral convolutions and fuse into a single stride-4 map with a top-down ladder of bilinear upsample-add-$3{\times}3$ blocks.
Our decoder consists of a learned channel collapse and upscaling.
A $3{\times}3$ convolution reduces the feature map to $4$ channels, and then we pixel-shuffle it to obtain a single-channel map at half the input resolution.
Finally, we apply a sigmoid activation.
For long-range detection, we additionally use a second heatmap decoder that detects only distant objects.\looseness=-1

We construct the target heatmap $H$ from the ground-truth 3D boxes.
To do so, we project the eight corners of each 3D box into all camera images using the camera intrinsics and extrinsics, discard corners behind each camera, and form a 2D bounding box in each view from the minimum and maximum coordinates of the remaining projections.
We scale its width and height by $0.8$ while preserving its center and assign each enclosed pixel $(i,j)$ the target value $H_{ij}=2\sigma(\delta\bar{d})-1$, where $\sigma$ denotes the sigmoid function, $\bar{d}$ is the mean camera-frame depth of all eight corners, and $\delta>0$ controls the depth weighting.
The target thus increases monotonically from $0$ to $1$ with depth, assigning higher values to more distant objects.
We render the boxes from far to near, allowing nearer objects to overwrite farther ones in overlapping regions.
Finally, we smooth the heatmap with a Gaussian kernel with a standard deviation of $3$ pixels and bilinearly resize it to the output resolution.
The far-range decoder is supervised in the same way, but only with objects whose mean depth exceeds a threshold.
We supervise both decoders with a weighted mean squared error loss.
The heatmap network is pretrained standalone and frozen during the detector training, because this keeps its splits deterministic and makes the training more stable.}

{\parskip=2pt
\noindent\textbf{Quadtree Splitting.}
To split the image into patches, the image is first tiled into base cells with side length $p\,2^{L-1}$ pixels, given the ViT's native
patch size $p$ and the number of quadtree levels $L$ ($128$ for $p = 16$, $L = 4$).
A cell is then subdivided into four children whenever the heatmap over its region, reduced by a maximum, exceeds a threshold $\tau$.
The test is repeated on the children until the maximum depth is reached.
Every leaf patch is resized to $p \times p$ and embedded by the ViT's \emph{pretrained} patch-embedding convolution, so a level-$\ell$ leaf replaces $4^{\,L-1-\ell}$ native patches by a single token.
A hard token budget~$T$ per camera image limits the number of tokens spent on busy frames to reduce worst-case latency.
Splits are therefore done in best-first order, which spends the budget on the hottest nodes first.
Each token carries its leaf's level and $(x,y)$ offset in pixels from the top-left corner of the image, providing all the geometry required for positional encoding and feature reconstruction below.}

{\parskip=2pt
\noindent\textbf{ViT Modifications.}
Since the leaf tokens are no longer a regular grid, we make all grid-dependent components of the ViT position-explicit.
The pretrained absolute position embedding is bicubically interpolated to the grid of each token's own level and gathered at the token's position.
The rotary frequencies~\cite{su2024roformer} are evaluated at the continuous leaf position instead of on integer grid indices.
As the number of tokens depends on the content of the input images, we employ sequence-packing to process the shorter but variable-sized token sequences in each frame.
Thus, we concatenate the tokens of each view into one Morton-ordered sequence and process them jointly, with a block-diagonal attention mask preventing attention between tokens of different images.
With this approach, we avoid padding the token sequences, which would be necessary with conventional batching.
The attention mask grows quadratically with the length of the packed sequence, but this is still efficient in our case because our token sequences are significantly shorter than in a standard ViT.}

{\parskip=2pt
\noindent\textbf{Efficient Feature Map Reconstruction.}
We propose an efficient reconstruction of a dense feature pyramid from the quadtree partition and the output token sequence.
Following~\cite{havtorn2023msvit}, a straightforward approach first constructs a dense block-constant map by filling each leaf's spatial extent with its corresponding token.
A SimFPN then creates multi-scale features at strides $4$-$32$.
However, this replicates coarse-leaf tokens across many cells, introducing redundant computation in the SimFPN.
Except for its $3{\times}3$ convolutions, every SimFPN layer operates on a single cell or, in the stride-32 branch, an aligned $2{\times}2$ block.
We therefore compute these layers directly on the tokens before reconstructing the dense maps.
The $1{\times}1$ convolutions, LayerNorms, and GELU act independently on each token.
The non-overlapping transposed convolutions, whose kernel size equals their stride, become linear projections followed by pixel shuffle, preserving the distinct outputs at each spatial position.
The $2{\times}2$ convolution with stride 2 of the stride-32 branch becomes a linear layer as well.
The quadtree alignment ensures that each input block either lies entirely within a coarse leaf or consists of four finest-level sibling leaves.
Within a coarse leaf, all four input cells contain the same token.
We therefore sum the kernel's weight matrices over its four spatial positions and use the resulting matrix as the weight of a linear layer applied to that token, retaining the original bias.
In the other case, we apply the linear projection to the concatenated sibling tokens, which are consecutive in the Morton-ordered packed sequence.
Finally, we gather the outputs at each stride onto a dense map and apply the remaining $3{\times}3$ convolutions and their LayerNorms.
Our reconstruction method is mathematically equivalent to applying the original SimFPN to the dense block-constant map, but avoids redundant computations.}

\section{Experimental Evaluation}\label{sec:experiments}
We benchmark FocusFormer3D on nuScenes~\cite{caesar2020nuscenes} and Argoverse~2~\cite{wilson2023argoverse} and compare it with existing token compression methods.
We further isolate the contributions of objectness-guided splitting, coarse tokens, heatmap quality and depth weighting, token-budget control, and efficient feature reconstruction through ablations.
Unless otherwise noted, we report official dataset metrics and follow established training and evaluation protocols for comparability.

\subsection{Implementation and Training Details}\label{sec:impl}
We train one heatmap network per dataset and input resolution for 50 epochs, using the training data and augmentations of the corresponding detector.
The heatmap network shares the detector's optimizer, learning-rate schedule, gradient clipping, and mixed precision settings, with a learning rate of $2{\times}10^{-4}$ and a batch size of 32.
We use $\delta=0.1$.
Foreground pixels receive twice the loss weight, with additional weighting for small or thin classes such as bicycles and pedestrians.

We follow the Sparse4Dv3~\cite{lin2023sparse4d} training recipe, using AdamW, cosine learning-rate decay with a 500-iteration warm-up, mixed-precision training, and the same data augmentations.
Our ViT-L backbone is initialized with EVA-02~\cite{fang2024eva} weights and further pretrained on COCO~\cite{lin2014microsoft} and Objects365~\cite{shao2019objects365}, following our baselines.
We use a base learning rate of $2{\times}10^{-4}$ ($1.5{\times}10^{-4}$ at $384{\times}768$) with a $0.1{\times}$ multiplier on the backbone.
We clip gradients at an $\ell_2$ norm of 5 and use a stochastic depth rate of 0.3.
The batch size is 32, reduced to 24 at $384{\times}768$ and on Argoverse~2.
We train for 100 epochs on nuScenes and 80 epochs on Argoverse~2, with the latter subsampled to 2\,Hz.
For the long-range 150\,m perception range of Argoverse~2, we increase the number of object queries from 900 to 1800.
The uniform Sparse4Dv3 baselines use the same training recipe.

Since the quadtree root cells must tile the image, both image dimensions must be multiples of the coarsest patch size $p\,2^{L-1}$, so we choose valid resolutions close to those of prior works.
We use $L{=}4$ levels at $384{\times}768$ and $L{=}5$ at $512{\times}1024$ and $512{\times}1536$.
On nuScenes, we use a split threshold of $\tau{=}0.325$ and a budget of $T{=}1024$ tokens per image, reduced to $T{=}512$ at $384{\times}768$.
Our standard Argoverse~2 configuration uses $\tau{=}0.30$ and $T{=}768$.
The far-range configuration is detailed in~\cref{sec:additional-implementation}.

{\parskip=2pt
\noindent\textbf{Latency Evaluation.}
Our main latency measurements use a single RTX~3090, batch size one, and full FP32 precision, following all our baselines.
For~\cref{tab:nusc-det,tab:track,tab:argoverse}, we follow the StreamPETR~\cite{wang2023streamPETR} protocol adopted by ToC3D and SEPatch3D, using the default PyTorch attention implementation with TF32 matmul enabled.
For~\cref{tab:store3d}, we follow the SToRe3D~\cite{papais2026store3d} protocol, which disables TF32 and attaches the PyTorch profiler.
Latencies are compared within each protocol.
Since FocusFormer3D's token count and latency depend on image content, we report both mean and p99 latency, using p99 to approximate worst-case latency because the observed maximum latency varies across repeated evaluations of the same model.
Additional measurements with mixed precision and FlashAttention-2~\cite{dao2024flashattention}, together with a component-wise analysis, are provided in~\cref{sec:additional-experiments}.}

\subsection{Main Results}\label{sec:results}
We compare FocusFormer3D with state-of-the-art camera-based 3D object detection and tracking methods using uniform ViT tokenization, as well as state-of-the-art token compression methods, across input resolutions, datasets, and perception ranges.
We also evaluate both Sparse4Dv3- and StreamPETR-based variants of FocusFormer3D to assess generalization across base detectors and separate tokenization gains from differences in the detector architecture.

{\parskip=2pt
\noindent\textbf{nuScenes Detection.}
\begin{table*}[t]
    \centering
    \caption{Comparison with the state of the art on the nuScenes validation set (ViT-L backbones).
    $^{p}$ marks numbers quoted from the comparison table of SEPatch3D~\cite{ji2026sePatch3d}.
    Unmarked rows are models trained by us, measured under the StreamPETR protocol  following SEPatch3D (FP32 with TF32 matmul, single RTX~3090).
    p99 Lat. is the 99th percentile latency per frame over the whole validation set, which cited works do not report.
    Unless otherwise noted, relative speedups are computed at the same resolution, with $\dagger$ against StreamPETR~\cite{wang2023streamPETR},
    $\ddagger$ against StreamPETR at our resolutions
    and $\star$ against our Sparse4Dv3 baseline. Following~\cite{ji2026sePatch3d}, the $640{\times}1600$ SEPatch3D rows
    are compared against the $800{\times}1600$ StreamPETR baseline.}
    \setlength{\tabcolsep}{1.6mm}{
    \resizebox{\ifdim\width>\linewidth\linewidth\else\width\fi}{!}{
    \begin{tabular}{c|c|c c|c c c c c|c c c}
    \hline
    Methods & Resolution & NDS (\%) $\uparrow$ & mAP (\%) $\uparrow$ & mATE $\downarrow$ & mASE $\downarrow$ & mAOE $\downarrow$ & mAVE $\downarrow$ & mAAE $\downarrow$ & Infe. Time (ms) $\downarrow$ & Back. Time (ms) $\downarrow$ & p99 Lat. (ms) $\downarrow$ \\
    \hline
    StreamPETR$^{p}$~\cite{wang2023streamPETR} & 320x800 & 61.2 & 52.1 & 0.552 & 0.251 & 0.249 & 0.237 & 0.196 & 317.0 & 290.0 & - \\
    ToC3D-fast$^{p}$~\cite{zhang2024toc3d} & 320x800 & 60.9 & 51.7 & 0.552 & 0.250 & 0.268 & 0.229 & 0.195 & 281.0 (-11.4\%)$^{\dagger}$ & 253.0 (-12.8\%)$^{\dagger}$ & - \\
    ToC3D-faster$^{p}$~\cite{zhang2024toc3d} & 320x800 & 60.5 & 51.3 & 0.562 & 0.250 & 0.265 & 0.230 & 0.203 & 237.2 (-25.2\%)$^{\dagger}$ & 209.0 (-28.0\%)$^{\dagger}$ & - \\
    SEPatch3D-fast$^{p}$~\cite{ji2026sePatch3d} & 320x800 & 61.2 & 52.1 & 0.557 & 0.253 & 0.270 & 0.236 & 0.199 & 250.2 (-21.1\%)$^{\dagger}$ & 223.6 (-22.9\%)$^{\dagger}$ & - \\
    SEPatch3D-faster$^{p}$~\cite{ji2026sePatch3d} & 320x800 & 60.3 & 51.6 & 0.574 & 0.258 & 0.288 & 0.236 & 0.198 & 194.3 (-38.7\%)$^{\dagger}$ & 167.9 (-42.1\%)$^{\dagger}$ & - \\
    StreamPETR~\cite{wang2023streamPETR} & 384x768 & 59.6 & 50.9 & 0.587 & 0.258 & 0.304 & 0.237 & 0.201 & 352.7 & 321.2 & 358.4 \\
    SEPatch3D-faster~\cite{ji2026sePatch3d} & 384x768 & 59.5 & 49.8 & 0.576 & 0.258 & 0.263 & 0.245 & 0.198 & 282.1 (-20.0\%)$^{\ddagger}$ & 254.2 (-20.9\%)$^{\ddagger}$ & 327.2 (-8.7\%)$^{\ddagger}$ \\
    \rowcolor{gray!20}
    \textbf{FocusFormer3D} (StreamPETR) & 384x768 & 61.0 & 51.7 & 0.535 & 0.255 & 0.260 & 0.240 & 0.197 & 127.6 (\textcolor[rgb]{1,0.31,0.51}{-63.8\%})$^{\ddagger}$ & 82.7 (\textcolor[rgb]{1,0.31,0.51}{-74.2\%})$^{\ddagger}$ & 180.2 (\textcolor[rgb]{1,0.31,0.51}{-49.7\%})$^{\ddagger}$ \\
    Sparse4Dv3~\cite{lin2023sparse4d} & 384x768 & 64.2 & 54.6 & 0.458 & 0.256 & 0.239 & 0.172 & 0.178 & 331.3 & 285.9 & 337.3 \\
    \rowcolor{gray!20}
    \textbf{FocusFormer3D} & 384x768 & 62.9 & 52.4 & 0.473 & 0.258 & 0.235 & 0.175 & 0.188 & 107.4 (\textcolor[rgb]{1,0.31,0.51}{-67.6\%})$^{\star}$ & 65.0 (\textcolor[rgb]{1,0.31,0.51}{-77.3\%})$^{\star}$ & 165.0 (\textcolor[rgb]{1,0.31,0.51}{-51.1\%})$^{\star}$ \\
    \hline
    StreamPETR$^{p}$~\cite{wang2023streamPETR} & 800x1600 & 62.7 & 55.8 & 0.552 & 0.256 & 0.287 & 0.225 & 0.201 & 1309.9 & 1222.4 & - \\
    ToC3D-fast$^{p}$~\cite{zhang2024toc3d} & 800x1600 & 62.6 & 54.9 & 0.536 & 0.254 & 0.259 & 0.230 & 0.206 & 1051.9 (-19.7\%)$^{\dagger}$ & 964.8 (-21.1\%)$^{\dagger}$ & - \\
    ToC3D-faster$^{p}$~\cite{zhang2024toc3d} & 800x1600 & 61.9 & 54.3 & 0.560 & 0.257 & 0.230 & 0.234 & 0.201 & 878.5 (-33.0\%)$^{\dagger}$ & 791.0 (-35.3\%)$^{\dagger}$ & - \\
    tgGBC$^{p}$~\cite{xu2025accelerate} & 800x1600 & 61.1 & 53.4 & 0.584 & 0.259 & 0.274 & 0.237 & 0.204 & 817.7 (-37.6\%)$^{\dagger}$ & - & - \\
    SEPatch3D-fast$^{p}$~\cite{ji2026sePatch3d} & 640x1600 & 62.7 & 54.5 & 0.526 & 0.256 & 0.235 & 0.236 & 0.207 & 675.4 (-48.4\%)$^{\dagger}$ & 622.5 (-49.1\%)$^{\dagger}$ & - \\
    SEPatch3D-faster$^{p}$~\cite{ji2026sePatch3d} & 640x1600 & 62.4 & 54.2 & 0.523 & 0.255 & 0.252 & 0.242 & 0.195 & 554.4 (-57.7\%)$^{\dagger}$ & 507.7 (-58.5\%)$^{\dagger}$ & - \\
    StreamPETR~\cite{wang2023streamPETR} & 512x1536 & 62.5 & 54.8 & 0.563 & 0.257 & 0.251 & 0.223 & 0.197 & 760.7 & 698.4 & 783.8 \\
    SEPatch3D-faster~\cite{ji2026sePatch3d} & 512x1536 & 62.4 & 54.4 & 0.528 & 0.257 & 0.262 & 0.240 & 0.198 & 544.3 (-28.4\%)$^{\ddagger}$ & 492.1 (-29.5\%)$^{\ddagger}$ & 580.2 (-26.0\%)$^{\ddagger}$ \\
    \rowcolor{gray!20}
    \textbf{FocusFormer3D} (StreamPETR) & 512x1536 & 62.5 & 53.9 & 0.531 & 0.254 & 0.249 & 0.218 & 0.197 & 319.2 (\textcolor[rgb]{1,0.31,0.51}{-58.0\%})$^{\ddagger}$ & 217.1 (\textcolor[rgb]{1,0.31,0.51}{-68.9\%})$^{\ddagger}$ & 412.5 (\textcolor[rgb]{1,0.31,0.51}{-47.4\%})$^{\ddagger}$ \\
    Sparse4Dv3~\cite{lin2023sparse4d} & 512x1536 & 66.5 & 58.5 & 0.438 & 0.256 & 0.228 & 0.165 & 0.191 & 755.9 & 700.7 & 773.1 \\
    \rowcolor{gray!20}
    \textbf{FocusFormer3D} & 512x1536 & 65.8 & 57.3 & 0.454 & 0.253 & 0.223 & 0.164 & 0.191 & 223.6 (\textcolor[rgb]{1,0.31,0.51}{-70.4\%})$^{\star}$ & 173.1 (\textcolor[rgb]{1,0.31,0.51}{-75.3\%})$^{\star}$ & 357.5 (\textcolor[rgb]{1,0.31,0.51}{-53.8\%})$^{\star}$ \\
    \hline
    \end{tabular}
        }
    }
    \label{tab:nusc-det}
\end{table*}

\cref{tab:nusc-det} reports results on the nuScenes validation set.
Against dense baselines trained at the same resolution, FocusFormer3D reduces the mean end-to-end latency by $58.0\%$-$70.4\%$, which is far more than any prior method.
With StreamPETR, it reduces latency by $63.8\%$ at $384{\times}768$ and $58.0\%$ at $512{\times}1536$, while improving NDS by $1.4$ points and matching it, respectively.
With Sparse4Dv3, the corresponding latency reductions are $67.6\%$ and $70.4\%$, with NDS decreasing slightly by $1.3$ and $0.7$ points.
The Sparse4Dv3-based variant also reduces p99 latency by $51.1\%$ and $53.8\%$, demonstrating substantial gains even on object-rich frames.
For a controlled comparison, we retrain SEPatch3D-faster using the same detector, input resolution, and number of epochs as our StreamPETR-based FocusFormer3D.
FocusFormer3D is $2.2{\times}$ faster at $384{\times}768$ and $1.7{\times}$ faster at $512{\times}1536$, with slightly better NDS.
The high-resolution SEPatch3D retrain matches the reported $62.4$ NDS of its released $640{\times}1600$ counterpart.
Our comparisons control for input resolution.
As detailed in~\cref{subsec:sepatch-resolution}, SEPatch3D achieves smaller speedups at our resolutions because its published gains partly stem from lower input resolutions than the dense StreamPETR baseline and reduced window-attention padding.

\begin{table*}[t]
    \centering
    \caption{Comparison with SToRe3D on the nuScenes validation set, measured under the SToRe3D protocol (TF32 disabled, profiler attached).
    These latencies are therefore not comparable to those in \cref{tab:nusc-det}.
    $^{p}$ marks numbers quoted from SToRe3D~\cite{papais2026store3d}, except the ToC3D accuracies, which we take from ToC3D~\cite{zhang2024toc3d} because SToRe3D's copies do not match them.
    $^{\S}$ SToRe3D labels this row StreamPETR, but its figures are those of the RepDETR3D EVA02-L entry in the StreamPETR code repository.
    Relative gains are computed at the same resolution, with $\dagger$ against RepDETR3D and $\star$ against our Sparse4Dv3 baseline.}
    \setlength{\tabcolsep}{1.6mm}{
    \scalebox{0.68940}{
    \begin{tabular}{c|c|c c|c c}
    \hline
    Methods & Resolution & NDS (\%) $\uparrow$ & mAP (\%) $\uparrow$ & FPS $\uparrow$ & p99 Lat. (ms) $\downarrow$ \\
    \hline
    RepDETR3D$^{p,\S}$~\cite{wang2023streamPETR} & 320x800 & 60.8 & 52.1 & 2.2 & - \\
    ToC3D-fast$^{p}$~\cite{zhang2024toc3d} & 320x800 & 60.9 & 51.7 & 2.5 (+13.6\%)$^{\dagger}$ & - \\
    ToC3D-faster$^{p}$~\cite{zhang2024toc3d} & 320x800 & 60.5 & 51.3 & 3.1 (+40.9\%)$^{\dagger}$ & - \\
    SToRe3D-1/2$^{p}$~\cite{papais2026store3d} & 320x800 & 61.8 & 53.3 & 2.7 (+22.7\%)$^{\dagger}$ & - \\
    SToRe3D-1/3$^{p}$~\cite{papais2026store3d} & 320x800 & 60.9 & 52.3 & 3.5 (+59.1\%)$^{\dagger}$ & - \\
    SToRe3D-1/10$^{p}$~\cite{papais2026store3d} & 320x800 & 60.7 & 52.1 & 5.2 (+136.4\%)$^{\dagger}$ & - \\
    Sparse4Dv3~\cite{lin2023sparse4d} & 384x768 & 64.2 & 54.6 & 2.1 & 516.6 \\
    \rowcolor{gray!20}
    \textbf{FocusFormer3D} & 384x768 & 62.9 & 52.4 & 5.5 (\textcolor[rgb]{1,0.31,0.51}{+160.7\%})$^{\star}$ & 197.1 (\textcolor[rgb]{1,0.31,0.51}{-61.9\%})$^{\star}$ \\
    \hline
    Sparse4Dv3~\cite{lin2023sparse4d} & 512x1536 & 66.5 & 58.5 & 0.9 & 1134.5 \\
    \rowcolor{gray!20}
    \textbf{FocusFormer3D} & 512x1536 & 65.8 & 57.3 & 3.1 (\textcolor[rgb]{1,0.31,0.51}{+240.8\%})$^{\star}$ & 453.2 (\textcolor[rgb]{1,0.31,0.51}{-60.0\%})$^{\star}$ \\
    \hline
    \end{tabular}
    }
    }
    \vspace{-0.3cm}
    \label{tab:store3d}
\end{table*}

Across base detectors, our Sparse4Dv3-based variant also improves on the strongest reported compression results in both resolution settings.
At $384{\times}768$, it exceeds SEPatch3D-fast at $320{\times}800$ by $1.7$ NDS points while running $2.3{\times}$ faster.
At $512{\times}1536$, it surpasses SEPatch3D-fast at $640{\times}1600$ by $3.1$ NDS points while running $3.0{\times}$ faster.
Compared to the fastest version of SToRe3D~\cite{papais2026store3d}, FocusFormer3D achieves a larger relative increase in FPS ($160.7\%$ vs.\ $136.4\%$), while achieving $2.2$ points higher NDS~(\cref{tab:store3d}).
At higher resolution $512{\times}1536$, FocusFormer3D exceeds SToRe3D-1/2 at $320{\times}800$ by $0.4$ FPS and $4.0$ NDS points.}

{\parskip=2pt
\noindent\textbf{nuScenes Tracking.}
\begin{table*}[t]
    \centering
    \caption{Tracking performance on the nuScenes validation set (ViT-L backbones).
    $^{r}$ marks released checkpoints, re-evaluated with a greedy CenterPoint-style tracker~\cite{yin2021center} on their detections.
    $\star$ marks speedups against our Sparse4Dv3 baseline at the same resolution.}
    \setlength{\tabcolsep}{1.6mm}{
    \resizebox{\ifdim\width>\linewidth\linewidth\else\width\fi}{!}{
    \begin{tabular}{c|c|c c c c c c|c c c}
    \hline
    Methods & Resolution & AMOTA $\uparrow$ & AMOTP $\downarrow$ & RECALL $\uparrow$ & MOTAR $\uparrow$ & MOTA $\uparrow$ & MOTP $\downarrow$ & Infe. Time (ms) $\downarrow$ & Back. Time (ms) $\downarrow$ & p99 Lat. (ms) $\downarrow$ \\
    \hline
    StreamPETR$^{r}$~\cite{wang2023streamPETR} & 320x800 & 0.572 & 1.046 & 0.660 & 0.769 & 0.509 & 0.616 & - & - & - \\
    ToC3D-fast$^{r}$~\cite{zhang2024toc3d} & 320x800 & 0.567 & 1.063 & 0.649 & 0.790 & 0.513 & 0.628 & - & - & - \\
    ToC3D-faster$^{r}$~\cite{zhang2024toc3d} & 320x800 & 0.577 & 1.064 & 0.666 & 0.766 & 0.509 & 0.640 & - & - & - \\
    SEPatch3D-fast$^{r}$~\cite{ji2026sePatch3d} & 320x800 & 0.570 & 1.035 & 0.660 & 0.767 & 0.506 & 0.629 & - & - & - \\
    SEPatch3D-faster$^{r}$~\cite{ji2026sePatch3d} & 320x800 & 0.553 & 1.059 & 0.645 & 0.753 & 0.488 & 0.649 & - & - & - \\
    StreamPETR~\cite{wang2023streamPETR} & 384x768 & 0.559 & 1.067 & 0.641 & 0.761 & 0.487 & 0.656 & - & - & - \\
    \rowcolor{gray!20}
    \textbf{FocusFormer3D} (StreamPETR) & 384x768 & 0.575 & 1.053 & 0.661 & 0.768 & 0.508 & 0.635 & - & - & - \\
    Sparse4Dv3~\cite{lin2023sparse4d} & 384x768 & 0.608 & 0.962 & 0.688 & 0.785 & 0.541 & 0.569 & 331.3 & 285.9 & 337.3 \\
    \rowcolor{gray!20}
    \textbf{FocusFormer3D} & 384x768 & 0.582 & 0.997 & 0.664 & 0.762 & 0.512 & 0.583 & 107.4 (\textcolor[rgb]{1,0.31,0.51}{-67.6\%})$^{\star}$ & 65.0 (\textcolor[rgb]{1,0.31,0.51}{-77.3\%})$^{\star}$ & 165.0 (\textcolor[rgb]{1,0.31,0.51}{-51.1\%})$^{\star}$ \\
    \hline
    StreamPETR~\cite{wang2023streamPETR} & 800x1600 & 0.618 & 0.984 & 0.684 & 0.783 & 0.535 & 0.628 & - & - & - \\
    ToC3D-fast$^{r}$~\cite{zhang2024toc3d} & 800x1600 & 0.627 & 0.984 & 0.695 & 0.773 & 0.539 & 0.634 & - & - & - \\
    ToC3D-faster$^{r}$~\cite{zhang2024toc3d} & 800x1600 & 0.613 & 1.014 & 0.697 & 0.773 & 0.540 & 0.645 & - & - & - \\
    SEPatch3D-fast$^{r}$~\cite{ji2026sePatch3d} & 640x1600 & 0.606 & 0.990 & 0.688 & 0.788 & 0.544 & 0.622 & - & - & - \\
    SEPatch3D-faster$^{r}$~\cite{ji2026sePatch3d} & 640x1600 & 0.604 & 1.015 & 0.693 & 0.790 & 0.546 & 0.629 & - & - & - \\
    StreamPETR~\cite{wang2023streamPETR} & 512x1536 & 0.601 & 0.993 & 0.655 & 0.789 & 0.525 & 0.630 & - & - & - \\
    \rowcolor{gray!20}
    \textbf{FocusFormer3D} (StreamPETR) & 512x1536 & 0.605 & 0.991 & 0.683 & 0.782 & 0.535 & 0.612 & - & - & - \\
    Sparse4Dv3~\cite{lin2023sparse4d} & 512x1536 & 0.657 & 0.880 & 0.725 & 0.812 & 0.591 & 0.558 & 755.9 & 700.7 & 773.1 \\
    \rowcolor{gray!20}
    \textbf{FocusFormer3D} & 512x1536 & 0.653 & 0.899 & 0.726 & 0.798 & 0.582 & 0.569 & 223.6 (\textcolor[rgb]{1,0.31,0.51}{-70.4\%})$^{\star}$ & 173.1 (\textcolor[rgb]{1,0.31,0.51}{-75.3\%})$^{\star}$ & 357.5 (\textcolor[rgb]{1,0.31,0.51}{-53.8\%})$^{\star}$ \\
    \hline
    \end{tabular}
    }
    }
    \label{tab:track}
\end{table*}

FocusFormer3D also preserves competitive tracking accuracy~(\cref{tab:track}).
Relative to Sparse4Dv3, AMOTA decreases by $2.6$ points at $384{\times}768$ and only $0.4$ points at $512{\times}1536$, while retaining the detection latency gains.
Compared with token-compression methods in the literature, our Sparse4Dv3-based FocusFormer3D exceeds the best method at both resolutions, outperforming the strongest prior method, ToC3D-fast, by $2.6$~AMOTA~points at high resolution.
Sparse4Dv3 and FocusFormer3D perform tracking-by-attention with no extra tracking latency overhead.
For StreamPETR, ToC3D, and SEPatch3D, we apply the separate CenterPoint-style tracker~\cite{yin2021center} used by StreamPETR~\cite{wang2023streamPETR} to their detections.
We therefore omit tracking latencies for these methods and refer to~\cref{tab:nusc-det} as a lower bound.}

{\parskip=2pt
\noindent\textbf{Argoverse~2 Detection.}
\begin{table*}[t]
   \centering
    \caption{Comparison with the state of the art on the Argoverse~2 validation set (ViT-L backbones, 150\,m long-range).
    $^{p}$ marks numbers quoted from SEPatch3D~\cite{ji2026sePatch3d}.
    For Far3D, accuracy is quoted from~\cite{jiang2024far3d}, and latency is measured on our retrained Far3D, since no ViT-L checkpoint is publicly released.
    All other rows are trained by us, and all latencies we measure follow the protocol of~\cref{tab:nusc-det}.
    In the two far-range rows, the ViT processes one camera at a time, as Far3D requires this to fit into the 24~GB of the RTX~3090.
    Relative speedups are computed at the same resolution, with $\dagger$ against StreamPETR and $\star$ against Sparse4Dv3.}
   \setlength{\tabcolsep}{3.4mm}{
   \resizebox{\ifdim\width>\linewidth\linewidth\else\width\fi}{!}{
   \begin{tabular}{c|c|c c|c c c|c c c}
   \hline
   Methods & Resolution & CDS (\%) $\uparrow$ & mAP (\%) $\uparrow$ & mATE $\downarrow$ & mASE $\downarrow$ & mAOE $\downarrow$ & Infe. Time (ms) $\downarrow$ & Back. Time (ms) $\downarrow$ & p99 Lat. (ms) $\downarrow$ \\
   \hline
   StreamPETR$^{p}$~\cite{wang2023streamPETR} & 640x960 & 19.0 & 25.7 & 0.816 & 0.316 & 0.454 & 683.1 & 626.1 & - \\
   SEPatch3D-fast$^{p}$~\cite{ji2026sePatch3d} & 640x960 & 18.5 & 25.3 & 0.808 & 0.308 & 0.468 & 483.8 (-29.2\%)$^{\dagger}$ & 443.1 (-29.2\%)$^{\dagger}$ & - \\
   SEPatch3D-faster$^{p}$~\cite{ji2026sePatch3d} & 640x960 & 18.1 & 24.8 & 0.803 & 0.303 & 0.487 & 405.1 (-40.7\%)$^{\dagger}$ & 370.7 (-40.8\%)$^{\dagger}$ & - \\
   Sparse4Dv3~\cite{lin2023sparse4d} & 512x1024 & 24.1 & 31.8 & 0.693 & 0.295 & 0.493 & 900.4 & 828.0 & 976.8 \\
   \rowcolor{gray!20}
   \textbf{FocusFormer3D} & 512x1024 & 22.4 & 29.7 & 0.733 & 0.289 & 0.508 & 230.2 (\textcolor[rgb]{1,0.31,0.51}{-74.4\%})$^{\star}$ & 162.3 (\textcolor[rgb]{1,0.31,0.51}{-80.4\%})$^{\star}$ & 310.2 (\textcolor[rgb]{1,0.31,0.51}{-68.2\%})$^{\star}$ \\
   \hline
   Far3D~\cite{jiang2024far3d} & 1536x1536 & 23.9 & 31.6 & 0.732 & 0.303 & 0.459 & 4652.6 & 4481.7 & 4692.2 \\
   \rowcolor{gray!20}
   \textbf{FocusFormer3D far-range} & 1024x2048 & 24.8 & 32.9 & 0.736 & 0.294 & 0.477 & 525.3 & 442.3 & 753.7 \\
   \hline
   \end{tabular}
       }
   }
   \vspace{-0.2cm}
   \label{tab:argoverse}
\end{table*}

On Argoverse~2, FocusFormer3D at $512{\times}1024$ reduces mean end-to-end latency by $74.4\%$ and p99 latency by $68.2\%$ relative to Sparse4Dv3, with decreases of $1.7$ CDS and $2.1$ mAP points~(\cref{tab:argoverse}).
It also exceeds SEPatch3D-fast by $3.9$ CDS points at less than half its latency.
The considerably harder 150\,m evaluation range of Argoverse~2 makes high-resolution features particularly important for distant objects that occupy only a few pixels~\cite{jiang2024far3d}.
We therefore build a far-range variant at $1024{\times}2048$ with one additional quadtree level ($L=6$).
A second heatmap decoder guides splits into this finest level for objects beyond 50\,m, while shallower levels use the regular objectness heatmap.
This variant achieves $24.8$ CDS and $32.9$ mAP, surpassing the published ViT-L Far3D results at $1536{\times}1536$ by $0.9$ CDS and $1.3$ mAP points while running $\approx{8.9}\times$ faster.
Notably, our far-range method also outperforms Sparse4Dv3 at $512{\times}1024$ by $0.7$~CDS~points and $1.1$~mAP~points, while running $1.7\times$ faster.
These results demonstrate that FocusFormer3D can efficiently exploit higher input resolutions for long-range detection.
Class-wise and range-wise evaluations and additional qualitative results are presented in~\cref{sec:additional-experiments,sec:qual-results}.}

\subsection{Ablation Study}
We ablate FocusFormer3D's core components on the nuScenes validation set at $512{\times}1536$, using the latency evaluation protocol of~\cref{tab:nusc-det,tab:argoverse}.
For the variants in~\cref{tab:ablation}, we train each from scratch and recalibrate the split threshold to match FocusFormer3D's average token count per frame.

{\parskip=2pt
\noindent\textbf{Heatmap Split Criterion.}\label{subsec:entropy-based-splitting}
\begin{figure*}
  \centering
  \begin{minipage}[t]{0.49\linewidth}
    \setlength{\apteaserimgw}{\dimexpr\linewidth-9pt\relax}
    \apimgbox{apblue}{apbluebg}{FocusFormer3D (ours)}{Split where the objectness heatmap fires}{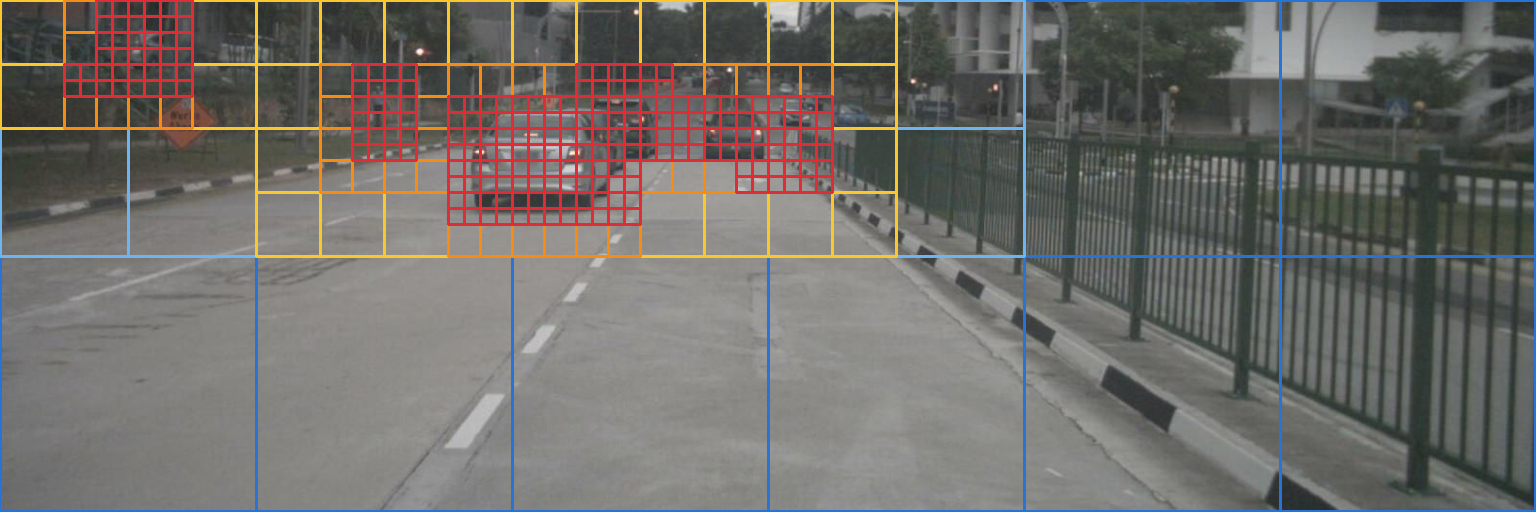}
  \end{minipage}
  \hfill
  \begin{minipage}[t]{0.49\linewidth}
    \setlength{\apteaserimgw}{\dimexpr\linewidth-9pt\relax}
    \apimgbox{apgray}{apgraybg}{Entropy split}{Split where image has high local entropy}{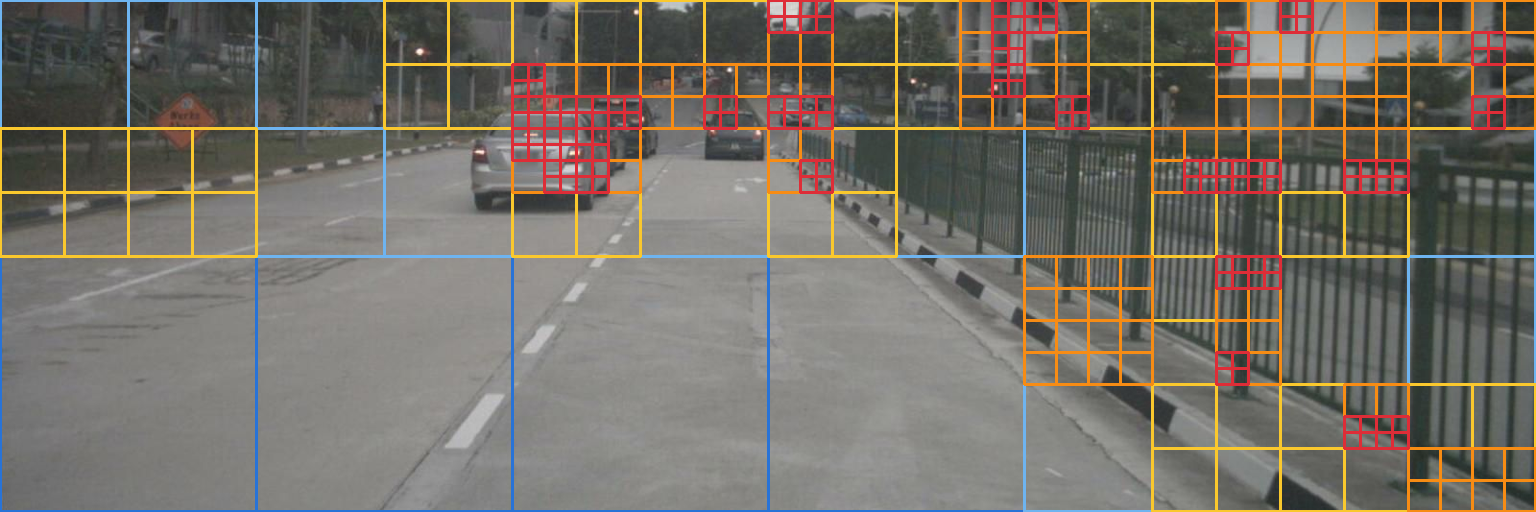}
  \end{minipage}

  \caption{Quadtree splits on a frame from the nuScenes validation set, at a matched budget.
  Our objectness criterion (left) spends the fine leaves on the traffic participants, whereas the entropy-driven one~\cite{choudhury2025apt} (right) spends them on high-frequency background.
  Leaves colored by level as in Figure~\ref{fig:intro}, \apleafkey.}
  \label{fig:qt-splits}
  \vspace{-0.3cm}
\end{figure*}

First, we replace our objectness-guided split criterion with entropy-based splitting, following~\cite{choudhury2025apt}.
In~\cref{fig:qt-splits}, our criterion allocates fine patch tokens to traffic participants, including three cars on the road, a pedestrian, and a parked car.
Entropy-based splitting instead allocates many fine patches to textured background regions, such as the fence, while assigning far fewer to the pedestrian and parked car.
This unfavorable allocation reduces NDS by $6.70$ points, mAP by $9.70$ points, and AMOTA by $16.5$ points~(\cref{tab:ablation}).
End-to-end latency drops by $14.6\%$ since no heatmap network is required.
These results highlight the importance of task-relevant patch allocation and support the additional computation of our heatmap network.
Adding APT's zero-initialized coarse patch correction network~\cite{choudhury2025apt} slightly improves NDS, mAP, and AMOTA over the entropy-based splitting alone, but adds $\approx{14}$~ms end-to-end latency.}

\begin{table}[t]
    \centering
    \caption{Ablations on the nuScenes validation set, ViT-L at $512{\times}1536$.
    In every variant, the split threshold is re-calibrated, so that the average number of tokens per frame stays constant.}
    \setlength{\tabcolsep}{2.6mm}{
    \resizebox{\ifdim\width>\linewidth\linewidth\else\width\fi}{!}{
    \begin{tabular}{l|c c c|c}
    \hline
    Variant & NDS (\%) $\uparrow$ & mAP (\%) $\uparrow$ & AMOTA $\uparrow$ & Infe. Time (ms) $\downarrow$ \\
    \hline
    \rowcolor{gray!20}
    \textbf{FocusFormer3D} & 65.82 & 57.33 & 0.653 & 223.6 \\
    \quad Entropy-driven split & 59.12 {\scriptsize \textcolor[rgb]{1,0.31,0.51}{($-6.70$)}} & 47.63 {\scriptsize \textcolor[rgb]{1,0.31,0.51}{($-9.70$)}} & 0.488 {\scriptsize \textcolor[rgb]{1,0.31,0.51}{($-0.165$)}} & 190.9 {\scriptsize \textcolor[rgb]{0.1,0.6,0.3}{($-14.6\%$)}} \\
    \qquad + Patch correction & 59.30 {\scriptsize \textcolor[rgb]{1,0.31,0.51}{($-6.52$)}} & 47.84 {\scriptsize \textcolor[rgb]{1,0.31,0.51}{($-9.49$)}} & 0.505 {\scriptsize \textcolor[rgb]{1,0.31,0.51}{($-0.148$)}} & 204.8 {\scriptsize \textcolor[rgb]{0.1,0.6,0.3}{($-8.4\%$)}} \\
    \quad Token pruning & 65.20 {\scriptsize \textcolor[rgb]{1,0.31,0.51}{($-0.62$)}} & 56.20 {\scriptsize \textcolor[rgb]{1,0.31,0.51}{($-1.13$)}} & 0.647 {\scriptsize \textcolor[rgb]{1,0.31,0.51}{($-0.006$)}} & 215.5 {\scriptsize \textcolor[rgb]{0.1,0.6,0.3}{($-3.6\%$)}} \\
    \quad Oracle heatmap & 70.54 {\scriptsize \textcolor[rgb]{0.1,0.6,0.3}{($+4.72$)}} & 65.39 {\scriptsize \textcolor[rgb]{0.1,0.6,0.3}{($+8.06$)}} & 0.718 {\scriptsize \textcolor[rgb]{0.1,0.6,0.3}{($+0.065$)}} & - \\
    \quad Binary targets & 63.30 {\scriptsize \textcolor[rgb]{1,0.31,0.51}{($-2.52$)}} & 53.01 {\scriptsize \textcolor[rgb]{1,0.31,0.51}{($-4.32$)}} & 0.593 {\scriptsize \textcolor[rgb]{1,0.31,0.51}{($-0.060$)}} & 221.4 {\scriptsize \textcolor[rgb]{0.1,0.6,0.3}{($-1.0\%$)}} \\
    \hline
    \end{tabular}
    }
    }
    \vspace{-0.3cm}
    \label{tab:ablation}
\end{table}

{\parskip=2pt
\noindent\textbf{Coarse Tokens.}
To verify that coarse tokens carry important information, we compare our quadtree to a pruning strategy that discards all coarse tokens after splitting, so that only fine native $p{\times}p$ patches pass through the ViT and parts of the image remain uncovered.
At the same average token count, this reduces NDS by $0.62$ points, mAP by $1.13$ points, and AMOTA by $0.6$ points~(\cref{tab:ablation}).
Coarse tokens thus preserve useful context and information beyond the regions receiving fine patches, improving accuracy at the same token count.}

{\parskip=2pt
\noindent\textbf{Heatmap Network.}
To assess the influence of heatmap quality, we evaluate an oracle variant that uses the ground-truth target heatmap to guide patch splitting.
This variant outperforms both FocusFormer3D and the Sparse4Dv3 baseline~(\cref{tab:ablation}).
We hypothesize that the resulting patch layout provides privileged information about object locations, making overall detection significantly easier.
Finally, removing depth weighting by assigning the same amplitude to all object targets reduces NDS by $2.52$, mAP by $4.32$, and AMOTA by $6.0$ points~(\cref{tab:ablation}), highlighting its importance to our approach.}

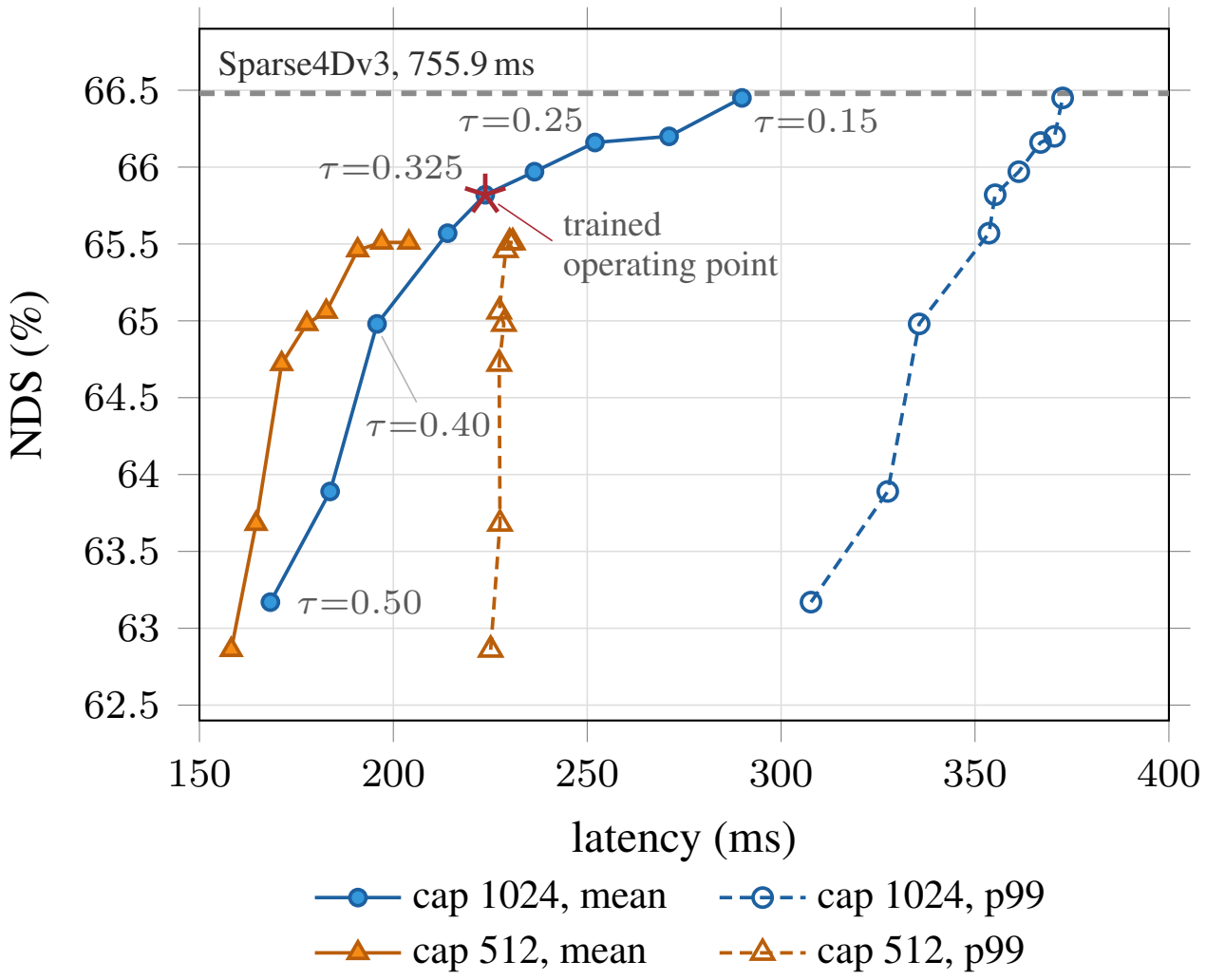
\begin{figure}[t]
  \centering
  \begin{tikzpicture}
    \begin{axis}[
      width=\linewidth, height=6.4cm,
      xlabel={latency (ms)}, ylabel={NDS (\%)},
      xlabel near ticks, ylabel near ticks,
      xmin=150, xmax=400, ymin=62.4, ymax=66.9,
      xtick distance=50, ytick distance=0.5,
      grid=both, grid style={apgray!20, line width=0.3pt},
      tick align=outside, tick label style={font=\footnotesize},
      label style={font=\small},
      legend style={font=\footnotesize, at={(0.5,-0.2)}, anchor=north,
                    draw=none, fill=none,
                    /tikz/every even column/.append style={column sep=8pt}},
      legend columns=2, legend cell align=left,
    ]
      \addplot[apblue, mark=*, mark size=1.6pt, mark options={fill=apbluepop},
               line width=0.7pt]
        coordinates {(168.3,63.17) (183.7,63.89) (195.8,64.98) (214.0,65.57)
                     (223.7,65.82) (236.4,65.97) (252.0,66.16) (271.1,66.20)
                     (289.9,66.45)};
      \addlegendentry{cap 1024, mean}
      \addplot[apblue, mark=o, mark size=1.9pt, mark options={fill=white, solid},
               line width=0.7pt, dash pattern=on 2.5pt off 1.5pt]
        coordinates {(307.7,63.17) (327.5,63.89) (335.6,64.98) (353.6,65.57)
                     (355.2,65.82) (361.3,65.97) (366.9,66.16) (370.5,66.20)
                     (372.6,66.45)};
      \addlegendentry{cap 1024, p99}
      \addplot[aporange, mark=triangle*, mark size=2.2pt, mark options={fill=aporangepop},
               line width=0.7pt]
        coordinates {(158.2,62.86) (164.6,63.68) (171.2,64.72) (177.7,64.98)
                     (182.7,65.06) (190.8,65.46) (197.0,65.51) (204.0,65.51)};
      \addlegendentry{cap 512, mean}
      \addplot[aporange, mark=triangle, mark size=2.5pt, mark options={fill=white, solid},
               line width=0.7pt, dash pattern=on 2.5pt off 1.5pt]
        coordinates {(225.1,62.86) (227.5,63.68) (227.3,64.72) (228.5,64.98)
                     (227.3,65.06) (229.0,65.46) (230.0,65.51) (230.8,65.51)};
      \addlegendentry{cap 512, p99}
      \addplot[only marks, apred, mark=star, mark size=4.2pt, line width=0.9pt,
               forget plot]
        coordinates {(223.7,65.82)};
      \draw[apred, line width=0.3pt] (axis cs:227.0,65.76) -- (axis cs:241.0,65.52);
      \node[apthrlab,align=left,anchor=west] at (axis cs:241.0,65.48)
        {trained\\operating point};
      \addplot[apgray!70, line width=1.1pt, dash pattern=on 3pt off 2pt,
               forget plot]
        coordinates {(150,66.48) (400,66.48)};
      \node[apthrlab,text=apgray!50!black,anchor=south west] at (axis cs:152,66.48) {Sparse4Dv3, 755.9\,ms};
      \node[apthrlab,anchor=west,xshift=3pt] at (axis cs:168.3,63.17) {$\tau{=}0.50$};
      \draw[apgray!45, line width=0.3pt] (axis cs:197.0,64.90) -- (axis cs:206.0,64.47);
      \node[apthrlab,anchor=north] at (axis cs:209.0,64.47) {$\tau{=}0.40$};
      \node[apthrlab,anchor=south east,xshift=-2pt,yshift=1pt] at (axis cs:223.7,65.82) {$\tau{=}0.325$};
      \node[apthrlab,anchor=south east] at (axis cs:252.0,66.16) {$\tau{=}0.25$};
      \node[apthrlab,anchor=north west] at (axis cs:289.9,66.45) {$\tau{=}0.15$};
    \end{axis}
  \end{tikzpicture}
  \caption{Accuracy-latency trade-off of the split threshold $\tau$ and the token cap on the nuScenes validation set, for the ViT-L model at $512{\times}1536$.}
  \label{fig:thr-sweep}
  \vspace{-0.3cm}
\end{figure}

{\parskip=2pt
\noindent\textbf{Split Threshold.}
The split threshold $\tau$ controls the accuracy-latency trade-off.
Using the same checkpoint, we sweep $\tau$ at inference time for our default token budget~$T{=}1024$ and a tighter budget~$T{=}512$.
With $T{=}1024$, lowering $\tau$ increases both NDS and latency across the evaluated thresholds~(\cref{fig:thr-sweep}).
At $\tau{=}0.15$, FocusFormer3D nearly matches the dense Sparse4Dv3 baseline's NDS while remaining more than twice as fast in both mean and p99 latency.
Reducing the budget to $T{=}512$ keeps p99 latency near $230$\,ms across the sweep.
Both budgets yield a similar latency-accuracy curve, but the tighter budget limits the gains from lower thresholds, with NDS saturating near $65.5$.
This indicates that the available fine patches become insufficient on frames containing many objects.
Nevertheless, $T{=}512$ at $\tau{=}0.20$ reduces p99 latency by $35\%$ compared with $T{=}1024$ at $\tau{=}0.35$, at similar mean latency and accuracy.
The token budget therefore provides additional control over approximate worst-case latency.}

\begin{table}[t]
    \centering
    \caption{Our optimized feature map reconstruction compared to the original SimFPN~\cite{li2022vitDet}.}
    \setlength{\tabcolsep}{2.6mm}{
    \resizebox{\ifdim\width>\linewidth\linewidth\else\width\fi}{!}{
    \begin{tabular}{l|c|c c}
    \hline
    \multirow{2}{*}{Neck} & \multirow{2}{*}{NDS (\%) $\uparrow$} & \multicolumn{2}{c}{Latency (ms) $\downarrow$} \\
     & & Reconstr. & End-to-end \\
    \hline
    SimFPN~\cite{li2022vitDet} & 65.82 & 51.4 & 254.8 \\
    \rowcolor{gray!20}
    \textbf{Ours (per-token)} & 65.82 & \textbf{20.6} {\scriptsize \textcolor[rgb]{0.1,0.6,0.3}{($-59.9\%$)}} & \textbf{223.6} {\scriptsize \textcolor[rgb]{0.1,0.6,0.3}{($-12.2\%$)}} \\
    \hline
    \end{tabular}
    }
    }
    \label{tab:neck-ablation}
    \vspace{-0.2cm}
\end{table}

{\parskip=2pt
\noindent\textbf{Efficient Reconstruction.}
Compared to the original SimFPN, our efficient reconstruction leaves NDS unchanged, as expected, and reduces the average reconstruction latency by $59.9\%$ from $51.4$~ms to $20.6$~ms, improving end-to-end latency by $31.2$~ms on average~(\cref{tab:neck-ablation}).}

\section{Conclusion}
We introduced FocusFormer3D for efficient ViT-based 3D object detection and tracking at high image resolutions.
Our method combines objectness-guided quadtree tokenization with efficient feature pyramid reconstruction to reduce computation while preserving fine object details and coarse scene context.
Experiments on nuScenes and Argoverse~2 demonstrate a better accuracy-latency trade-off than prior token compression methods across resolutions and base detectors.
Ablations validate our patch allocation strategy and show that our efficient reconstruction further reduces latency without affecting accuracy.
FocusFormer3D thus retains much of the accuracy of dense high-resolution ViTs at substantially lower inference latency.

{\parskip=2pt
\noindent\textbf{Limitations and Future Work.}
Our heatmap supervision is designed for 3D object detection. Thus, we plan to adapt it to online vectorized HD mapping and 3D occupancy prediction.
With an oracle heatmap derived from ground-truth boxes, FocusFormer3D surpasses the dense Sparse4Dv3 baseline~(\cref{tab:ablation}).
Motivated by this result, we will explore alternative architectures and larger-scale pretraining for the heatmap network to improve patch allocation.}

\section*{LLM Usage Statement}
We used Claude (Anthropic) to assist with implementing code snippets, identifying bugs, and refactoring existing code.
We used Claude and ChatGPT (OpenAI) to help create figures and to refine author-written text through grammar and spelling corrections, and sentence rephrasing.
We used DeepL to translate words and sentences into English.
The authors retain full responsibility for the scientific content and all submitted material.

\section*{Acknowledgement}
This research has been conducted as part of the HIDDEN project, which is funded by the European Union, under grant agreement No 101202228. Views and opinions expressed are however those of the author(s) only and do not necessarily reflect those of the European Union or the European Climate, Infrastructure and Environment Executive Agency (CINEA). Neither the European Union nor the granting authority can be held responsible for them.
Additionally, this work was funded by the Deutsche Forschungsgemeinschaft (DFG, German Research Foundation) under grant number 539134284, through EFRE (FEIH\_2698644) and the state of Baden-Württemberg.
{
    \small
    \bibliographystyle{ieeenat_fullname}
    \bibliography{main}
}

\clearpage
\maketitlesupplementary
{\parskip=2pt\noindent We provide additional implementation details in~\cref{sec:additional-implementation}, further experiments in~\cref{sec:additional-experiments}, and qualitative results in~\cref{sec:qual-results}.}

\section{Additional Implementation Details}
\label{sec:additional-implementation}

{\parskip=2pt
\noindent\textbf{Far-Range Configuration.}
Our far-range Argoverse~2 variant uses an input resolution of $1024{\times}2048$, $L{=}6$ quadtree levels, and a budget of $T{=}2048$ tokens per image.
Splits into the additional finest level are guided by a second heatmap decoder trained to respond to objects beyond 50\,m, while all shallower splits use the regular objectness heatmap.
The per-level split thresholds are
$(\tau_0,\dots,\tau_4)=(0.117,\,0.118,\,0.082,\,0.041,\,0.0036)$.
The threshold $\tau_4$ applies to the far-range decoder and controls splits into the finest level.}

{\parskip=2pt
\noindent\textbf{SEPatch3D Resolution and Window Padding.}
\label{subsec:sepatch-resolution}
We retrain SEPatch3D-faster at $384{\times}768$ and $512{\times}1536$ using the same base detector, input resolutions, and number of epochs as our StreamPETR-based FocusFormer3D.
Relative to dense StreamPETR at the same resolution, its mean end-to-end latency reduction is $20.0\%$ at $384{\times}768$ and $28.4\%$ at $512{\times}1536$, compared to the published $38.7\%$ at $320{\times}800$.
Window padding contributes to this resolution dependence.

StreamPETR and SEPatch3D use $16{\times}16$ attention windows in 16 of their 24 transformer blocks and zero-pad the token grid to a multiple of the window size.
At $320{\times}800$, the dense $20{\times}50$ token grid is padded to $32{\times}64$, leaving approximately half the positions as padding.
SEPatch3D uses $20$-pixel patches on more than half of the frames, producing a $16{\times}40$ grid that requires padding only along its width.
In addition to reducing image tokens through larger patches, this reduces the number of zero-padding tokens processed by the attention blocks.
Part of its published latency savings therefore comes from reducing the baseline's window padding.

At $384{\times}768$, the dense grid and both SEPatch3D patch grids are padded to the same $32{\times}48$ dimensions, eliminating this advantage in padded window size.
At $512{\times}1536$, the dense $32{\times}96$ grid requires no window padding, whereas padding increases the size of SEPatch3D's coarser grids by $22$-$34\%$.
FocusFormer3D uses packed block-diagonal attention without window attention and window padding, so its attention savings follow the token count at any resolution.

The published high-resolution SEPatch3D speedups compare $640{\times}1600$ inputs against a dense StreamPETR baseline at $800{\times}1600$.
Part of these speedups therefore comes from the lower input resolution.
Our matched-resolution comparisons remove this difference in input size.
At $512{\times}1536$, retrained SEPatch3D-faster achieves $62.4$ NDS, matching its published $640{\times}1600$ result at the reported precision.
At the same $512{\times}1536$ resolution, StreamPETR-based FocusFormer3D achieves $62.5$ NDS and runs $1.7{\times}$ faster than SEPatch3D-faster.}

\section{Additional Experiments}\label{sec:additional-experiments}
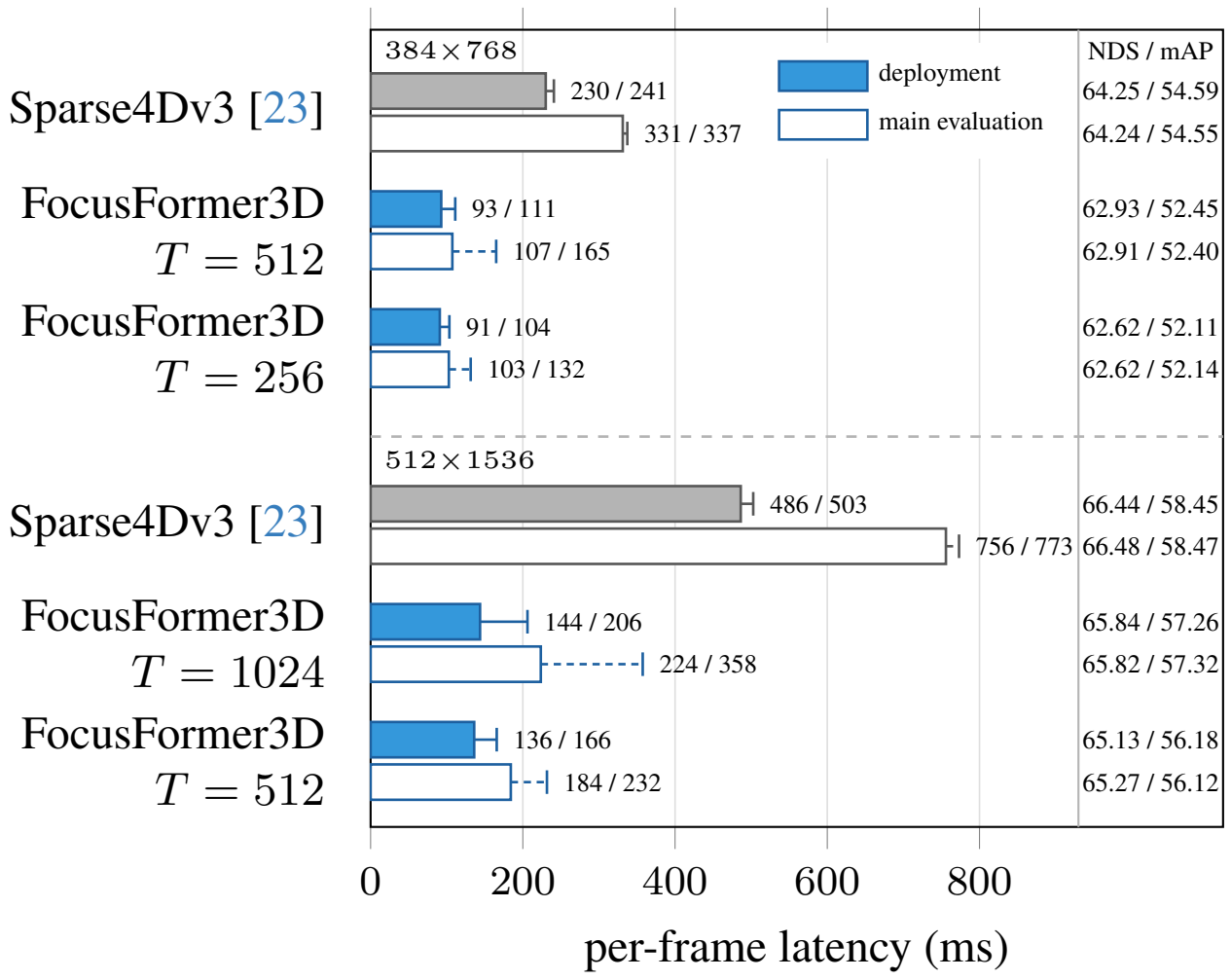
\begin{figure}[t]
  \centering
  \begin{tikzpicture}
    \begin{axis}[
      width=0.885\linewidth, height=7.0cm,
      xmin=0, xmax=1120, ymin=0.30, ymax=7.06,
      y dir=reverse,
      xlabel={per-frame latency (ms)},
      xlabel near ticks,
      xtick={0,200,400,600,800},
      ytick={1,2,3,4.5,5.5,6.5},
      yticklabels={{Sparse4Dv3~\cite{lin2023sparse4d}}, {FocusFormer3D\\$T=512$}, {FocusFormer3D\\$T=256$},
        {Sparse4Dv3~\cite{lin2023sparse4d}}, {FocusFormer3D\\$T=1024$}, {FocusFormer3D\\$T=512$}},
      yticklabel style={font=\small, align=right, xshift=-1pt},
      ytick style={draw=none},
      xmajorgrids=true, grid style={apgray!20, line width=0.3pt},
      tick align=outside, tick label style={font=\footnotesize},
      label style={font=\small},
      legend style={font=\tiny, at={(0.821,0.985)}, anchor=north east,
                    draw=none, fill=white, row sep=0.5pt},
      legend columns=1, legend cell align=left,
    ]
      \tikzset{
        apoursdep/.style={draw=apblue, fill=apbluepop, line width=0.5pt},
        apourspap/.style={draw=apblue, fill=white,     line width=0.5pt},
        apbasedep/.style={draw=apgray, fill=apgray!45, line width=0.5pt},
        apbasepap/.style={draw=apgray, fill=white,     line width=0.5pt},
        aplatlab/.style={font=\tiny, text=black, inner sep=1.6pt}}
      \def\aplat#1#2#3#4#5#6#7{\draw[#4] (axis cs:0,{#1-0.15}) rectangle (axis cs:#2,{#1+0.15});
        \draw[#4, fill=none, #5] (axis cs:#2,#1) -- (axis cs:#3,#1);
        \draw[#4, fill=none] (axis cs:#3,{#1-0.10}) -- (axis cs:#3,{#1+0.10});
        \node[aplatlab, anchor=west] at (axis cs:{#3+10},#1) {#6};
        \node[aplatlab, anchor=center] at (axis cs:1025,#1) {#7};}
      \aplat{0.82}{230.1}{240.8}{apbasedep}{}{230 / 241}{64.25 / 54.59}
      \aplat{1.18}{331.3}{337.3}{apbasepap}{dash pattern=on 1.4pt off 1.1pt}{331 / 337}{64.24 / 54.55}
      \aplat{1.82}{92.8}{111.2}{apoursdep}{}{93 / 111}{62.93 / 52.45}
      \aplat{2.18}{107.4}{165.0}{apourspap}{dash pattern=on 1.4pt off 1.1pt}{107 / 165}{62.91 / 52.40}
      \aplat{2.82}{90.9}{103.5}{apoursdep}{}{91 / 104}{62.62 / 52.11}
      \aplat{3.18}{102.8}{131.5}{apourspap}{dash pattern=on 1.4pt off 1.1pt}{103 / 132}{62.62 / 52.14}
      \aplat{4.32}{486.3}{502.7}{apbasedep}{}{486 / 503}{66.44 / 58.45}
      \aplat{4.68}{755.9}{773.1}{apbasepap}{dash pattern=on 1.4pt off 1.1pt}{756 / 773}{66.48 / 58.47}
      \aplat{5.32}{143.8}{206.1}{apoursdep}{}{144 / 206}{65.84 / 57.26}
      \aplat{5.68}{223.6}{357.5}{apourspap}{dash pattern=on 1.4pt off 1.1pt}{224 / 358}{65.82 / 57.32}
      \aplat{6.32}{136.1}{165.7}{apoursdep}{}{136 / 166}{65.13 / 56.18}
      \aplat{6.68}{184.2}{231.7}{apourspap}{dash pattern=on 1.4pt off 1.1pt}{184 / 232}{65.27 / 56.12}
      \draw[apgray!45, line width=0.4pt] (axis cs:930,0.30) -- (axis cs:930,7.06);
      \node[aplatlab, anchor=north] at (axis cs:1025,0.32) {NDS / mAP};
      \node[aplatlab, anchor=north west] at (axis cs:6,0.32) {$384{\times}768$};
      \node[aplatlab, anchor=north west] at (axis cs:6,3.79) {$512{\times}1536$};
      \draw[apgray!45, line width=0.5pt, dash pattern=on 2pt off 2pt]
        (axis cs:0,3.75) -- (axis cs:1120,3.75);
      \addlegendimage{area legend, draw=apblue, fill=apbluepop, line width=0.5pt}
      \addlegendentry{deployment}
      \addlegendimage{area legend, draw=apblue, fill=white, line width=0.5pt}
      \addlegendentry{main evaluation}
    \end{axis}
  \end{tikzpicture}
  \caption{Latency on the nuScenes validation set under deployment settings (mixed precision, FlashAttention-2) and our main evaluation protocol (FP32 with TF32 matmul and default PyTorch attention), using one RTX~3090 and batch size one.
  Bars and whiskers indicate mean and p99 latency, respectively, with mean / p99 values (ms) shown to their right.
  The final column reports NDS / mAP.}
  \vspace{-0.4cm}
  \label{fig:deploy-latency}
\end{figure}

{\parskip=2pt
\noindent\textbf{Deployment Latency.}
Although it is important to evaluate FocusFormer3D using the settings commonly found in the literature, we additionally provide results that more closely reflect a real-world deployment setting.
Thus, we evaluate accuracy and latency under mixed precision and FlashAttention-2 in~\cref{fig:deploy-latency}.
All methods achieve lower latency under the deployment settings, with negligible changes in accuracy, demonstrating that these optimizations improve inference efficiency without compromising detection performance.
Sparse4Dv3 benefits the most in absolute latency savings at both input resolutions.
For FocusFormer3D, the mean latency is also slightly lower, but the main improvement can be seen in the p99 tail.}

{\parskip=2pt
\noindent\textbf{Compute and Memory Measurements.}
\begin{table*}[t]
    \centering
    \caption{Compute and GPU memory on the nuScenes validation set.
    One sample of six cameras per forward pass, protocol of Table~\ref{tab:nusc-det}.
    Relative changes are given against the dense model on the same detector and at the same resolution, $\ddagger$ against
    StreamPETR and $\star$ against Sparse4Dv3.}
    \setlength{\tabcolsep}{1.6mm}{
    \scalebox{0.68940}{
    \begin{tabular}{c|c|c|c c c|c}
    \hline
    Methods & Resolution & Params (M)
    & \multicolumn{3}{c|}{GFLOPs $\downarrow$}
    & Memory (MB) $\downarrow$ \\
    \cline{4-7}
    & & & E2E & Back. & Neck & Peak \\
    \hline
    StreamPETR~\cite{wang2023streamPETR} & 384x768 & 316.6 & 5444 & 5340 & 12 & 2188 \\
    SEPatch3D-faster~\cite{ji2026sePatch3d} & 384x768 & 328.1 & 4317 (-20.7\%)$^{\ddagger}$ & 4232 (-20.7\%)$^{\ddagger}$ & 9 & 2347 (+7.3\%)$^{\ddagger}$ \\
    \rowcolor{gray!20}
    \textbf{FocusFormer3D} (StreamPETR) & 384x768 & 318.6 & 1213 (\textcolor[rgb]{1,0.31,0.51}{-77.7\%})$^{\ddagger}$ & 1109 (\textcolor[rgb]{1,0.31,0.51}{-79.2\%})$^{\ddagger}$ & 12 & 1820 (\textcolor[rgb]{1,0.31,0.51}{-16.8\%})$^{\ddagger}$ \\
    Sparse4Dv3~\cite{lin2023sparse4d} & 384x768 & 336.7 & 5144 & 4779 & 301 & 1934 \\
    \rowcolor{gray!20}
    \textbf{FocusFormer3D} & 384x768 & 338.6 & 942 (\textcolor[rgb]{1,0.31,0.51}{-81.7\%})$^{\star}$ & 690 (\textcolor[rgb]{1,0.31,0.51}{-85.6\%})$^{\star}$ & 189 & 1791 (\textcolor[rgb]{1,0.31,0.51}{-7.4\%})$^{\star}$ \\
    \hline
    StreamPETR~\cite{wang2023streamPETR} & 512x1536 & 316.6 & 12382 & 12157 & 31 & 2884 \\
    SEPatch3D-faster~\cite{ji2026sePatch3d} & 512x1536 & 328.1 & 8550 (-30.9\%)$^{\ddagger}$ & 8404 (-30.9\%)$^{\ddagger}$ & 19 & 6805 (+136.0\%)$^{\ddagger}$ \\
    \rowcolor{gray!20}
    \textbf{FocusFormer3D} (StreamPETR) & 512x1536 & 318.6 & 3447 (\textcolor[rgb]{1,0.31,0.51}{-72.2\%})$^{\ddagger}$ & 3222 (\textcolor[rgb]{1,0.31,0.51}{-73.5\%})$^{\ddagger}$ & 31 & 2791 (\textcolor[rgb]{1,0.31,0.51}{-3.2\%})$^{\ddagger}$ \\
    Sparse4Dv3~\cite{lin2023sparse4d} & 512x1536 & 336.7 & 12954 & 12087 & 803 & 4006 \\
    \rowcolor{gray!20}
    \textbf{FocusFormer3D} & 512x1536 & 338.6 & 2638 (\textcolor[rgb]{1,0.31,0.51}{-79.6\%})$^{\star}$ & 2070 (\textcolor[rgb]{1,0.31,0.51}{-82.9\%})$^{\star}$ & 504 & 2658 (\textcolor[rgb]{1,0.31,0.51}{-33.6\%})$^{\star}$ \\
    \hline
    \end{tabular}
    }
    }
    \label{tab:flops-mem}
\end{table*}

We report FLOPs and peak GPU~memory in~\cref{tab:flops-mem}.
As with latency, FocusFormer3D saves far more compute than SEPatch3D-faster, removing 72.2\% of the end-to-end FLOPs on StreamPETR at $512{\times}1536$ compared to 30.9\%.
It also lowers peak memory by up to 33.6\%, while SEPatch3D-faster needs up to $2.4\times$ the memory of the dense baseline.}

{\parskip=2pt
\noindent\textbf{Component-wise Latency Analysis.}
\begin{table}[t]
    \centering
    \caption{Per-component latency at $512{\times}1536$ over the whole nuScenes validation set. Numbers are slightly higher due to timing overhead.}
    \setlength{\tabcolsep}{1.2mm}{
    \resizebox{\ifdim\width>\linewidth\linewidth\else\width\fi}{!}{
    \begin{tabular}{l|c c|c c|c}
    \hline
    & \multicolumn{2}{c|}{Sparse4Dv3~\cite{lin2023sparse4d}} & \multicolumn{2}{c|}{FocusFormer3D} & \\
    Component & ms & \% & ms & \% & Speedup \\
    \hline
    \textbf{End-to-end} & 757.9 & 100.0 & 230.4 & 100.0 & 3.3$\times$ \\
    \hline
    \quad Host to GPU input copy & 12.6 & 1.7 & 12.0 & 5.2 & 1.0$\times$ \\
    \quad \textbf{Heatmap network} & - & - & 28.2 & 12.3 & - \\
    \quad \quad Encoder & - & - & 18.1 & 7.9 & - \\
    \quad \quad Decoder & - & - & 10.0 & 4.4 & - \\
    \quad \textbf{Image backbone incl.\ neck} & 700.8 & 92.5 & 149.5 & 64.9 & 4.7$\times$ \\
    \quad \quad Patch embedding & 2.1 & 0.3 & 4.3 & 1.9 & 0.5$\times$ \\
    \quad \quad \quad Quadtree build and leaf gather & - & - & 3.3 & 1.4 & - \\
    \quad \quad \quad $16{\times}16$ patch projection & 2.1 & 0.3 & 1.0 & 0.4 & 2.0$\times$ \\
    \quad \quad \textbf{ViT-L blocks} & 649.9 & 85.8 & 123.5 & 53.6 & 5.3$\times$ \\
    \quad \quad \quad q/k/v projections & 95.8 & 12.6 & 13.1 & 5.7 & 7.3$\times$ \\
    \quad \quad \quad RoPE & 54.0 & 7.1 & 5.5 & 2.4 & 9.8$\times$ \\
    \quad \quad \quad Attention core & 104.9 & 13.8 & 55.0 & 23.9 & 1.9$\times$ \\
    \quad \quad \quad Attention sub-LN and out projection & 32.1 & 4.2 & 5.4 & 2.3 & 6.0$\times$ \\
    \quad \quad \quad MLP (with SwiGLU) & 310.4 & 41.0 & 40.9 & 17.7 & 7.6$\times$ \\
    \quad \quad \quad Norms, residuals, windowing & 52.7 & 6.9 & 3.6 & 1.6 & 14.6$\times$ \\
    \quad \quad \textbf{Neck (SimFPN/Token neck)} & 47.0 & 6.2 & 20.5 & 8.9 & 2.3$\times$ \\
    \quad \quad \quad $3{\times}3$ conv and LN & 22.4 & 3.0 & 15.4 & 6.7 & 1.5$\times$ \\
    \quad \quad \quad Up/downsampling, $1{\times}1$ conv, LN & 24.6 & 3.2 & 2.1 & 0.9 & 11.7$\times$ \\
    \quad \quad \quad Token to grid gathers & - & - & 3.0 & 1.3 & - \\
    \quad \quad Position embedding and other & 1.8 & 0.2 & 1.2 & 0.5 & 1.5$\times$ \\
    \quad Feature reshape for deformable aggregation & 4.5 & 0.6 & 0.0 & 0.0 & - \\
    \quad \textbf{Sparse4Dv3 head} & 35.5 & 4.7 & 35.6 & 15.5 & 1.0$\times$ \\
    \quad Post-processing and other & 4.5 & 0.6 & 5.0 & 2.2 & 0.9$\times$ \\
    \hline
    \end{tabular}
    }
    }
    \label{tab:component-latency}
\end{table}

We provide a detailed latency analysis of Sparse4Dv3 and FocusFormer3D in~\cref{tab:component-latency}.
It measures latency per component at $512{\times}1536$ averaged over the whole nuScenes validation set.
We use CUDA events to time components.
The given latencies are up to $3\%$ higher than in \cref{tab:nusc-det} due to timing overhead.

FocusFormer3D accelerates almost every component, while introducing some additional computation for heatmap prediction and adaptive patch embedding.
Patch embedding takes approximately twice as long as in Sparse4Dv3 due to quadtree construction, leaf gathering, and resizing.
The ViT-L blocks account for the largest share of latency by far and achieve a $5.3\times$ speedup with FocusFormer3D.
This speedup primarily stems from reducing the number of tokens processed throughout the ViT, with the largest absolute savings in the MLPs and substantial reductions in token projections, positional encoding, and attention.
We also achieve a $2.3\times$ speedup in the neck.
Especially our efficient up- and downsampling of the packed, short token sequence takes significantly less time than the transposed convolutions of Sparse4Dv3's SimFPN.
Sparse4Dv3 spends another few milliseconds reshaping its multi-scale features to the format expected by the head's deformable aggregation, while our token neck directly outputs the expected shape.
Finally, both models use the same detection head with no difference in latency.

Ultimately, we achieve an overall speedup of $3.3\times$, as the latency savings in the ViT-L blocks and neck substantially outweigh the overhead of heatmap prediction and adaptive patch embedding.}

{\parskip=2pt
\noindent\textbf{Alternative Heatmap Network Architecture.}
\begin{table}[t]
    \centering
    \caption{Different heatmap network architectures on the nuScenes validation set, ViT-L at $512{\times}1536$.
    In every variant, the split threshold is re-calibrated, so that the average number of tokens per frame stays constant.}
    \setlength{\tabcolsep}{2.6mm}{
    \resizebox{\ifdim\width>\linewidth\linewidth\else\width\fi}{!}{
    \begin{tabular}{l|c c c|c}
    \hline
    Variant & NDS (\%) $\uparrow$ & mAP (\%) $\uparrow$ & AMOTA $\uparrow$ & Infe. Time (ms) $\downarrow$ \\
    \hline
    \rowcolor{gray!20}
    \textbf{FocusFormer3D} & 65.82 & 57.33 & 0.653 & 223.6 \\
    \quad ResNet-18 U-Net HM & 65.35 {\scriptsize \textcolor[rgb]{1,0.31,0.51}{($-0.47$)}} & 57.00 {\scriptsize \textcolor[rgb]{1,0.31,0.51}{($-0.33$)}} & 0.653 {\scriptsize \textcolor[rgb]{1,0.31,0.51}{($-0.001$)}} & 221.7 {\scriptsize \textcolor[rgb]{0.1,0.6,0.3}{($-0.8\%$)}} \\
    \quad ResNet-50 U-Net HM & 65.90 {\scriptsize \textcolor[rgb]{0.1,0.6,0.3}{($+0.08$)}} & 57.19 {\scriptsize \textcolor[rgb]{1,0.31,0.51}{($-0.14$)}} & 0.651 {\scriptsize \textcolor[rgb]{1,0.31,0.51}{($-0.003$)}} & 296.5 {\scriptsize \textcolor[rgb]{1,0.31,0.51}{($+32.6\%$)}} \\
    \hline
    \end{tabular}
    }
    }
    \label{tab:ablation-hm}
\end{table}

To verify our heatmap network architecture, we replace our heatmap network with a standardized network architecture with comparable latency.
In particular, we use a half-width ResNet-18~\cite{resnet} encoder followed by a U-Net~\cite{ronneberger2015u} decoder.
The decoder upsamples the stride-32 encoder output back to stride-2 in four stages.
Each stage doubles the resolution by nearest-neighbor interpolation, concatenates the encoder feature map of the same stride and applies two $3{\times}3$~convolutions with batch normalization and ReLU.
Finally, another $3{\times}3$~convolution followed by sigmoid predicts the heatmap.
We train the network with identical targets and training parameters as our default heatmap network.
This variant achieves slightly lower NDS and mAP, with comparable AMOTA and end-to-end latency~(\cref{tab:ablation-hm}).
Increasing capacity to a ResNet-50 encoder yields comparable accuracy but increases end-to-end latency by $32.6\%$.}

{\parskip=2pt
\noindent\textbf{Class-wise Evaluation.}
\begin{table*}[t]
    \centering
    \caption{Class-wise detection on the nuScenes validation set. Input resolution: $512{\times}1536$.}
    \setlength{\tabcolsep}{1.6mm}{
    \resizebox{\ifdim\width>\linewidth\linewidth\else\width\fi}{!}{
    \begin{tabular}{l|c c c|c c c c|c c c c c}
    \hline
    & \multicolumn{3}{c|}{AP (\%) $\uparrow$} & \multicolumn{4}{c|}{$\Delta$AP at threshold} & \multicolumn{5}{c}{$\Delta$TP error $\downarrow$} \\
    Class & Sparse4Dv3~\cite{lin2023sparse4d} & FocusFormer3D & $\Delta$ & 0.5\,m & 1\,m & 2\,m & 4\,m & ATE & ASE & AOE & AVE & AAE \\
    \hline
    car & 75.6 & 75.1 & \textcolor[rgb]{1,0.31,0.51}{$-0.5$} & \textcolor[rgb]{1,0.31,0.51}{$-0.9$} & $0.0$ & \textcolor[rgb]{1,0.31,0.51}{$-0.4$} & \textcolor[rgb]{1,0.31,0.51}{$-0.5$} & \textcolor[rgb]{1,0.31,0.51}{$+0.001$} & $0.000$ & $0.000$ & \textcolor[rgb]{0.1,0.6,0.3}{$-0.005$} & \textcolor[rgb]{1,0.31,0.51}{$+0.004$} \\
    truck & 50.3 & 50.9 & \textcolor[rgb]{0.1,0.6,0.3}{$+0.6$} & \textcolor[rgb]{1,0.31,0.51}{$-1.8$} & \textcolor[rgb]{0.1,0.6,0.3}{$+2.7$} & \textcolor[rgb]{0.1,0.6,0.3}{$+2.0$} & \textcolor[rgb]{1,0.31,0.51}{$-0.4$} & \textcolor[rgb]{1,0.31,0.51}{$+0.014$} & \textcolor[rgb]{1,0.31,0.51}{$+0.003$} & \textcolor[rgb]{0.1,0.6,0.3}{$-0.002$} & \textcolor[rgb]{1,0.31,0.51}{$+0.002$} & \textcolor[rgb]{0.1,0.6,0.3}{$-0.010$} \\
    bus & 61.1 & 58.3 & \textcolor[rgb]{1,0.31,0.51}{$-2.8$} & \textcolor[rgb]{0.1,0.6,0.3}{$+1.2$} & \textcolor[rgb]{1,0.31,0.51}{$-7.5$} & \textcolor[rgb]{1,0.31,0.51}{$-2.6$} & \textcolor[rgb]{1,0.31,0.51}{$-2.1$} & \textcolor[rgb]{1,0.31,0.51}{$+0.010$} & \textcolor[rgb]{1,0.31,0.51}{$+0.011$} & \textcolor[rgb]{1,0.31,0.51}{$+0.008$} & \textcolor[rgb]{0.1,0.6,0.3}{$-0.009$} & \textcolor[rgb]{0.1,0.6,0.3}{$-0.013$} \\
    trailer & 30.1 & 31.9 & \textcolor[rgb]{0.1,0.6,0.3}{$+1.8$} & \textcolor[rgb]{1,0.31,0.51}{$-0.1$} & \textcolor[rgb]{0.1,0.6,0.3}{$+4.5$} & \textcolor[rgb]{0.1,0.6,0.3}{$+2.8$} & $0.0$ & \textcolor[rgb]{0.1,0.6,0.3}{$-0.010$} & \textcolor[rgb]{1,0.31,0.51}{$+0.001$} & \textcolor[rgb]{0.1,0.6,0.3}{$-0.138$} & \textcolor[rgb]{0.1,0.6,0.3}{$-0.015$} & \textcolor[rgb]{0.1,0.6,0.3}{$-0.018$} \\
    constr. vehicle & 21.5 & 22.2 & \textcolor[rgb]{0.1,0.6,0.3}{$+0.7$} & $0.0$ & \textcolor[rgb]{0.1,0.6,0.3}{$+3.1$} & \textcolor[rgb]{0.1,0.6,0.3}{$+2.5$} & \textcolor[rgb]{1,0.31,0.51}{$-2.8$} & \textcolor[rgb]{0.1,0.6,0.3}{$-0.014$} & \textcolor[rgb]{0.1,0.6,0.3}{$-0.030$} & \textcolor[rgb]{1,0.31,0.51}{$+0.127$} & \textcolor[rgb]{1,0.31,0.51}{$+0.009$} & \textcolor[rgb]{1,0.31,0.51}{$+0.011$} \\
    pedestrian & 69.8 & 66.3 & \textcolor[rgb]{1,0.31,0.51}{$-3.5$} & \textcolor[rgb]{1,0.31,0.51}{$-5.9$} & \textcolor[rgb]{1,0.31,0.51}{$-5.1$} & \textcolor[rgb]{1,0.31,0.51}{$-1.7$} & \textcolor[rgb]{1,0.31,0.51}{$-1.1$} & \textcolor[rgb]{1,0.31,0.51}{$+0.045$} & \textcolor[rgb]{0.1,0.6,0.3}{$-0.004$} & \textcolor[rgb]{1,0.31,0.51}{$+0.010$} & \textcolor[rgb]{1,0.31,0.51}{$+0.012$} & \textcolor[rgb]{1,0.31,0.51}{$+0.002$} \\
    motorcycle & 68.8 & 63.4 & \textcolor[rgb]{1,0.31,0.51}{$-5.4$} & \textcolor[rgb]{1,0.31,0.51}{$-10.8$} & \textcolor[rgb]{1,0.31,0.51}{$-7.6$} & \textcolor[rgb]{1,0.31,0.51}{$-2.2$} & \textcolor[rgb]{1,0.31,0.51}{$-1.1$} & \textcolor[rgb]{1,0.31,0.51}{$+0.077$} & \textcolor[rgb]{0.1,0.6,0.3}{$-0.006$} & \textcolor[rgb]{0.1,0.6,0.3}{$-0.008$} & \textcolor[rgb]{0.1,0.6,0.3}{$-0.006$} & \textcolor[rgb]{1,0.31,0.51}{$+0.023$} \\
    bicycle & 64.9 & 64.5 & \textcolor[rgb]{1,0.31,0.51}{$-0.4$} & \textcolor[rgb]{0.1,0.6,0.3}{$+2.2$} & \textcolor[rgb]{1,0.31,0.51}{$-0.2$} & \textcolor[rgb]{1,0.31,0.51}{$-1.4$} & \textcolor[rgb]{1,0.31,0.51}{$-2.3$} & \textcolor[rgb]{0.1,0.6,0.3}{$-0.015$} & \textcolor[rgb]{1,0.31,0.51}{$+0.007$} & \textcolor[rgb]{0.1,0.6,0.3}{$-0.054$} & \textcolor[rgb]{1,0.31,0.51}{$+0.001$} & \textcolor[rgb]{0.1,0.6,0.3}{$-0.004$} \\
    traffic cone & 78.5 & 75.8 & \textcolor[rgb]{1,0.31,0.51}{$-2.7$} & \textcolor[rgb]{1,0.31,0.51}{$-4.2$} & \textcolor[rgb]{1,0.31,0.51}{$-3.5$} & \textcolor[rgb]{1,0.31,0.51}{$-2.0$} & \textcolor[rgb]{1,0.31,0.51}{$-1.0$} & \textcolor[rgb]{1,0.31,0.51}{$+0.032$} & \textcolor[rgb]{0.1,0.6,0.3}{$-0.013$} & - & - & - \\
    barrier & 64.1 & 64.5 & \textcolor[rgb]{0.1,0.6,0.3}{$+0.4$} & \textcolor[rgb]{1,0.31,0.51}{$-3.7$} & \textcolor[rgb]{0.1,0.6,0.3}{$+1.4$} & \textcolor[rgb]{0.1,0.6,0.3}{$+1.8$} & \textcolor[rgb]{0.1,0.6,0.3}{$+2.4$} & \textcolor[rgb]{1,0.31,0.51}{$+0.030$} & \textcolor[rgb]{0.1,0.6,0.3}{$-0.002$} & \textcolor[rgb]{1,0.31,0.51}{$+0.012$} & - & - \\
\hline
    \textbf{mean} & 58.5 & 57.3 & \textcolor[rgb]{1,0.31,0.51}{$-1.17$} & \textcolor[rgb]{1,0.31,0.51}{$-2.4$} & \textcolor[rgb]{1,0.31,0.51}{$-1.2$} & \textcolor[rgb]{1,0.31,0.51}{$-0.2$} & \textcolor[rgb]{1,0.31,0.51}{$-0.9$} & \textcolor[rgb]{1,0.31,0.51}{$+0.017$} & \textcolor[rgb]{0.1,0.6,0.3}{$-0.003$} & \textcolor[rgb]{0.1,0.6,0.3}{$-0.004$} & \textcolor[rgb]{0.1,0.6,0.3}{$-0.001$} & $0.000$ \\
    \hline
    \end{tabular}
    }
    }
    \label{tab:nusc-classwise}
\end{table*}

In~\cref{tab:nusc-classwise} we compare the class-wise metrics between Sparse4Dv3 and FocusFormer3D at $512\times 1536$ on the nuScenes validation set.
The results show that the biggest AP gaps are for motorcycles and pedestrians at strict matching thresholds.}

{\parskip=2pt
\noindent\textbf{Range-wise Evaluation.}
\begin{table*}[t]
    \centering
    \caption{Range-wise detection on the Argoverse~2 validation set.}
    \setlength{\tabcolsep}{2.0mm}{
    \resizebox{\ifdim\width>\linewidth\linewidth\else\width\fi}{!}{
    \begin{tabular}{c|c|c c c c c|c c c c c|c c}
    \hline
    & & \multicolumn{5}{c|}{$<50$\,m} & \multicolumn{5}{c|}{50 to 150\,m} & \multicolumn{2}{c}{0 to 150\,m} \\
    Methods & Resolution & mAP $\uparrow$ & CDS $\uparrow$ & mATE $\downarrow$ & mAOE $\downarrow$ & Recall $\uparrow$ & mAP $\uparrow$ & CDS $\uparrow$ & mATE $\downarrow$ & mAOE $\downarrow$ & Recall $\uparrow$ & mAP $\uparrow$ & CDS $\uparrow$ \\
    \hline
    Sparse4Dv3~\cite{lin2023sparse4d} & 512x1024 & \textbf{49.2} & \textbf{38.4} & \textbf{0.575} & 0.384 & 57.8 & 9.4 & 6.6 & 1.016 & 0.740 & 17.9 & 31.8 & 24.1 \\
    \rowcolor{gray!20}
    \textbf{FocusFormer3D} & 512x1024 & 46.7 & 36.0 & 0.611 & 0.385 & 55.3 & 8.1 & 5.6 & 1.094 & 0.789 & 16.6 & 29.7 & 22.4 \\
    \hline
    Far3D~\cite{jiang2024far3d} & 1536x1536 & 47.0 & 36.5 & 0.636 & \textbf{0.320} & \textbf{60.2} & 10.2 & 6.9 & 1.027 & 0.608 & 20.6 & 30.0 & 22.6 \\
    \rowcolor{gray!20}
    \textbf{FocusFormer3D far-range} & 1024x2048 & 49.1 & 38.1 & 0.610 & 0.347 & 59.3 & \textbf{11.9} & \textbf{8.3} & \textbf{0.993} & \textbf{0.526} & \textbf{22.4} & \textbf{32.9} & \textbf{24.8} \\
    \hline
    \end{tabular}
    }
    }
    \label{tab:argoverse-range}
\end{table*}

\cref{tab:argoverse-range} shows a range-wise evaluation of Sparse4Dv3, Far3D and FocusFormer3D on the Argoverse~2 validation set.
We evaluate objects at close range, i.e.,~less than $50$~m away, and at far range, i.e.,~$50$ to $150$~m away.
Since neither a configuration file nor a checkpoint is publicly available for ViT-L-based Far3D, we use our retrained model, which achieves slightly lower accuracy than the published results.

For all methods, the accuracy drops significantly at far range, which is expected because distant objects have fewer pixels in the camera images, making them harder to detect.
At the same input resolution, FocusFormer3D is not able to catch up to Sparse4Dv3 at either range, lacking $2.4$~CDS~points below $50$~m and $1$~CDS~point above $50$~m.
Far3D outperforms Sparse4Dv3 beyond $50$\,m by $0.3$ CDS points and $0.8$ mAP points, despite lower overall CDS and mAP.
This makes it the strongest prior method for far-range detection in this literature.
However, FocusFormer3D far-range is able to outperform Far3D above $50$~m and is only slightly behind Sparse4Dv3 below $50$~m.
Together with~\cref{tab:argoverse}, this shows that our model can efficiently leverage very high image resolutions to improve its far-range detection capabilities.}

{\parskip=2pt
\noindent\textbf{Weather and Illumination Robustness Analysis.}
\begin{table*}[t]
    \centering
    \caption{Results in varying weather and illumination conditions on the nuScenes validation set  using the splits introduced by \cite{schramm2024bevcar}.
    Day, rain and night comprise 111, 24 and 15 validation scenes.
    }
    \setlength{\tabcolsep}{2.0mm}{
    \resizebox{\ifdim\width>\linewidth\linewidth\else\width\fi}{!}{
    \begin{tabular}{c|c|c c c|c c c|c c c}
    \hline
    & & \multicolumn{3}{c|}{Day} & \multicolumn{3}{c|}{Rain} & \multicolumn{3}{c}{Night} \\
    Methods & Resolution & NDS $\uparrow$ & mAP $\uparrow$ & AMOTA $\uparrow$ & NDS $\uparrow$ & mAP $\uparrow$ & AMOTA $\uparrow$ & NDS $\uparrow$ & mAP $\uparrow$ & AMOTA $\uparrow$ \\
    \hline
    Sparse4Dv3~\cite{lin2023sparse4d} & 384x768 & 64.0 & 54.2 & 0.613 & 69.2 & 61.0 & 0.641 & 39.5 & 32.0 & 0.548 \\
    \rowcolor{gray!20}
    \textbf{FocusFormer3D} & 384x768 & 62.3 & 51.9 & 0.579 & 68.4 & 58.7 & 0.627 & 38.6 & 31.6 & 0.546 \\
    \hline
    Sparse4Dv3~\cite{lin2023sparse4d} & 512x1536 & \textbf{66.2} & \textbf{58.2} & \textbf{0.672} & 70.5 & \textbf{63.6} & 0.700 & \textbf{40.7} & 33.9 & \textbf{0.569} \\
    \rowcolor{gray!20}
    \textbf{FocusFormer3D} & 512x1536 & 65.3 & 56.6 & 0.654 & \textbf{70.8} & 63.1 & \textbf{0.705} & 40.5 & \textbf{35.0} & 0.547 \\
    \hline
    \end{tabular}
    }
    }
    \label{tab:analysis-weather}
\end{table*}

\cref{tab:analysis-weather} reports detection and tracking metrics of FocusFormer3D and Sparse4Dv3 under varying weather and illumination conditions on the nuScenes validation set.
A potential risk of our approach is that the heatmap network misses objects in difficult conditions.
However, the results show no such effect.
In rain, the gap to the dense baseline is smaller than during the day at both resolutions.
At $512{\times}1536$, FocusFormer3D even surpasses Sparse4Dv3 in rain by $0.3$~points NDS and $0.5$~points AMOTA.
At night, all models perform considerably worse, but FocusFormer3D remains within $1.0$~NDS points of Sparse4Dv3.
At $512{\times}1536$, it even exceeds the baseline's mAP by $1.1$~points.
Only the night AMOTA at $512{\times}1536$ decreases by $2.2$~points, which is similar to the gap during the day.
Overall, FocusFormer3D retains its accuracy across all conditions, which indicates that the heatmap network generalizes well to rain and low illumination.}

\section{Additional Qualitative Results}\label{sec:qual-results}
\begin{figure*}[hb]
  \centering
  \begin{minipage}[t]{0.49\linewidth}
    \setlength{\apteaserimgw}{\linewidth}
    \apimgcolumn{apblue}{apbluebg}{Objectness heatmap}{Output of the frozen heatmap branch}{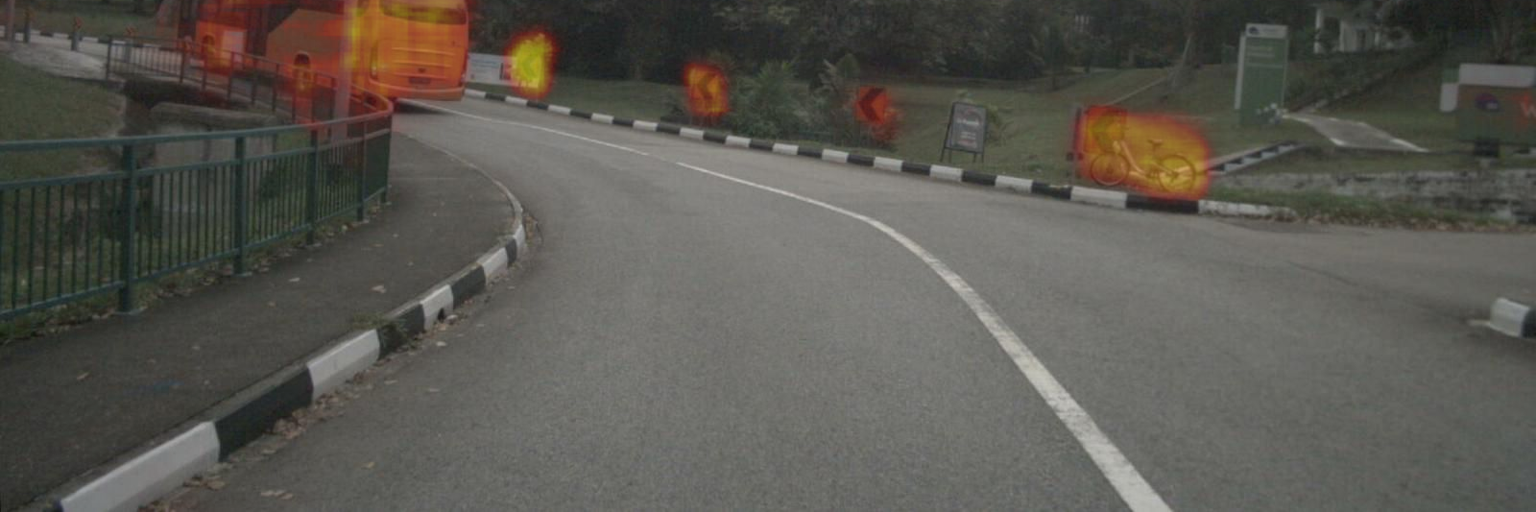,
       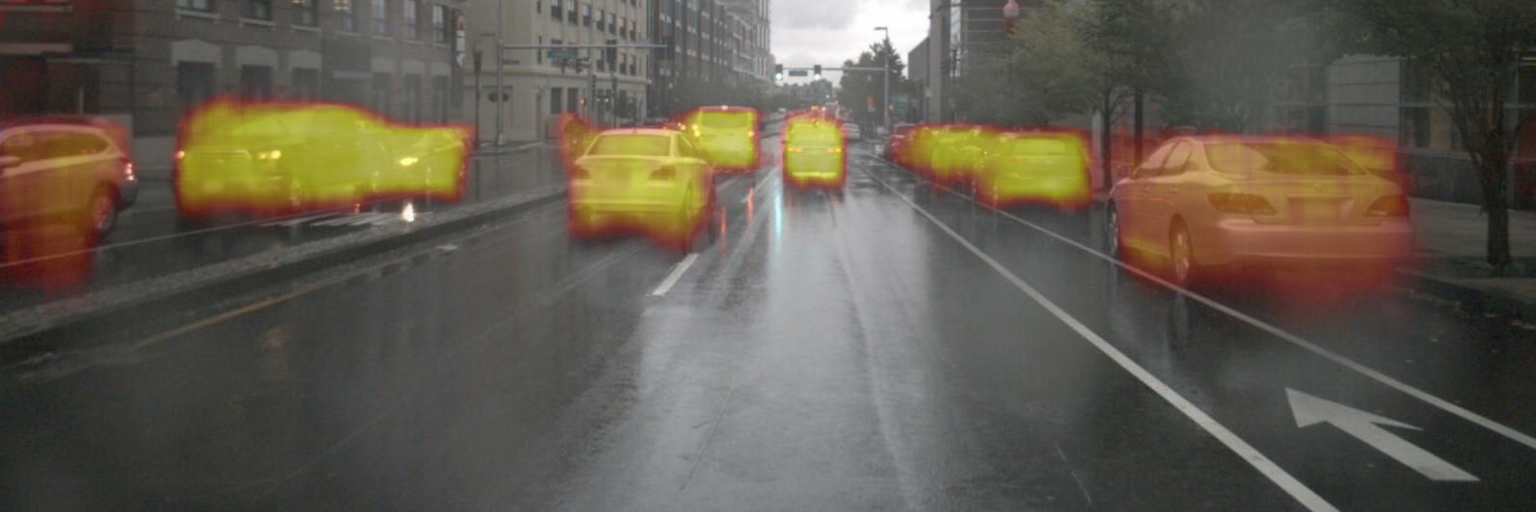,
       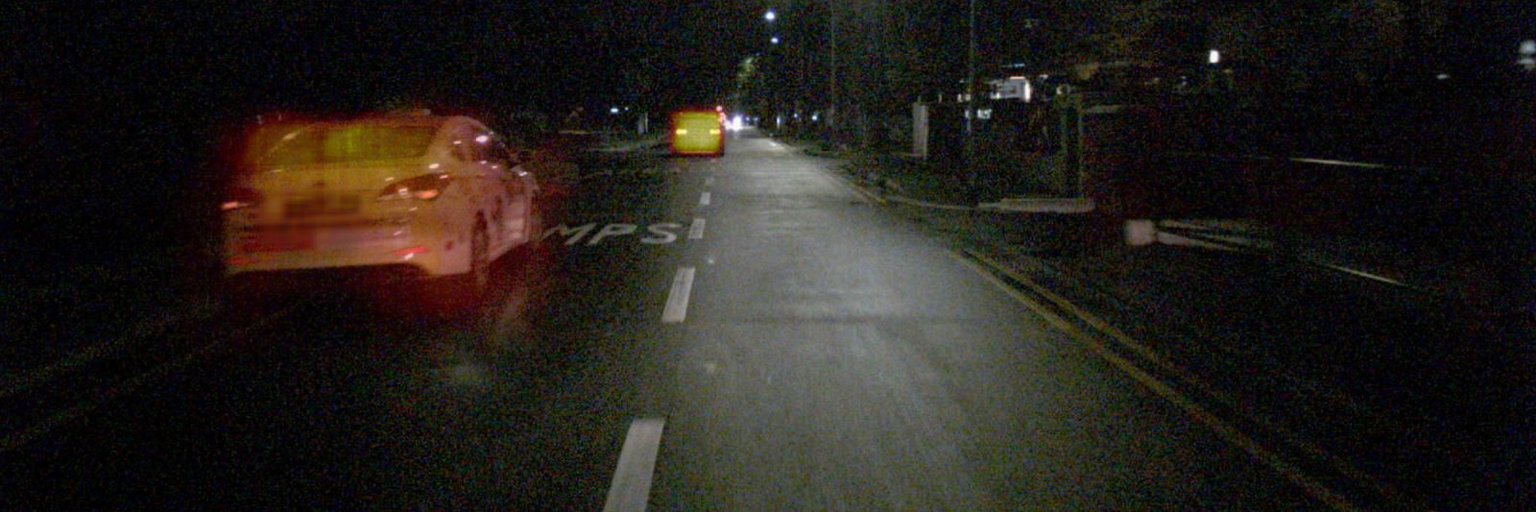,
       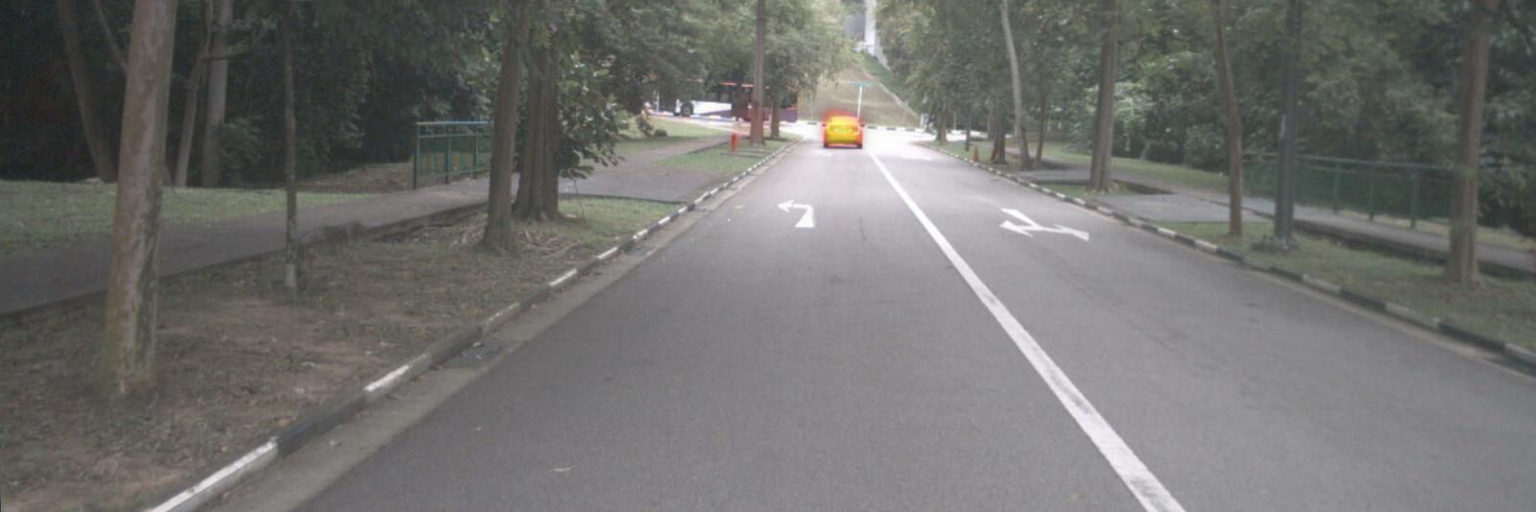,
       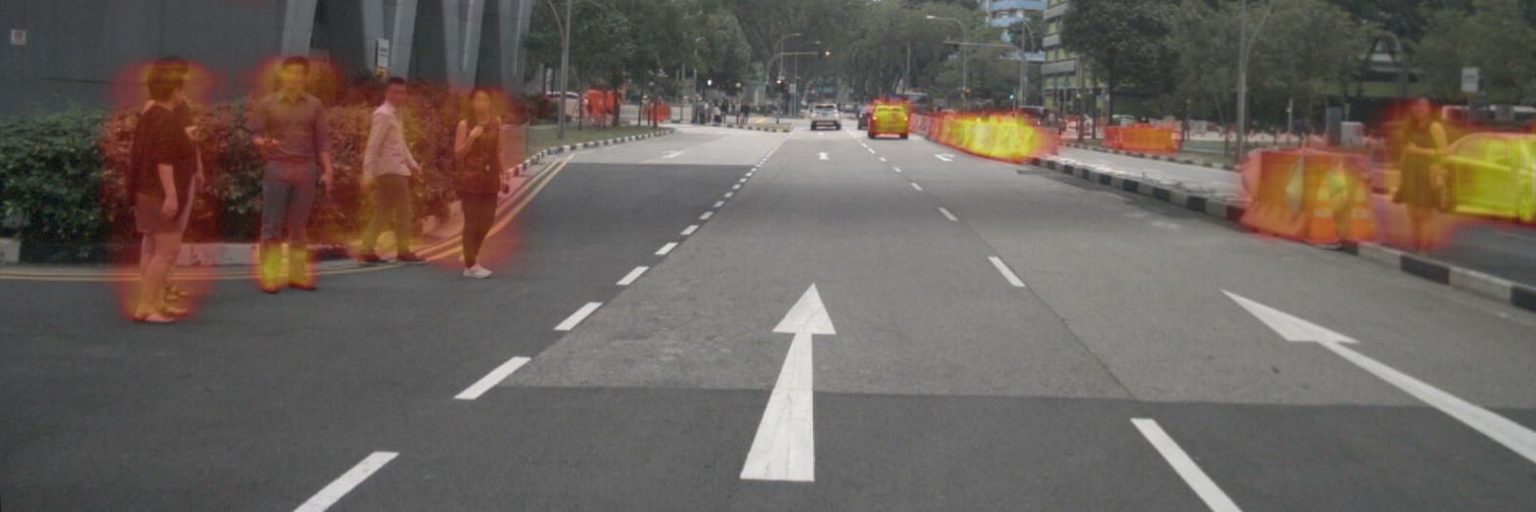}
  \end{minipage}
  \hfill
  \begin{minipage}[t]{0.49\linewidth}
    \setlength{\apteaserimgw}{\linewidth}
    \apimgcolumn{apblue}{apbluebg}{Quadtree split}{Patches chosen from the heatmap on the left}{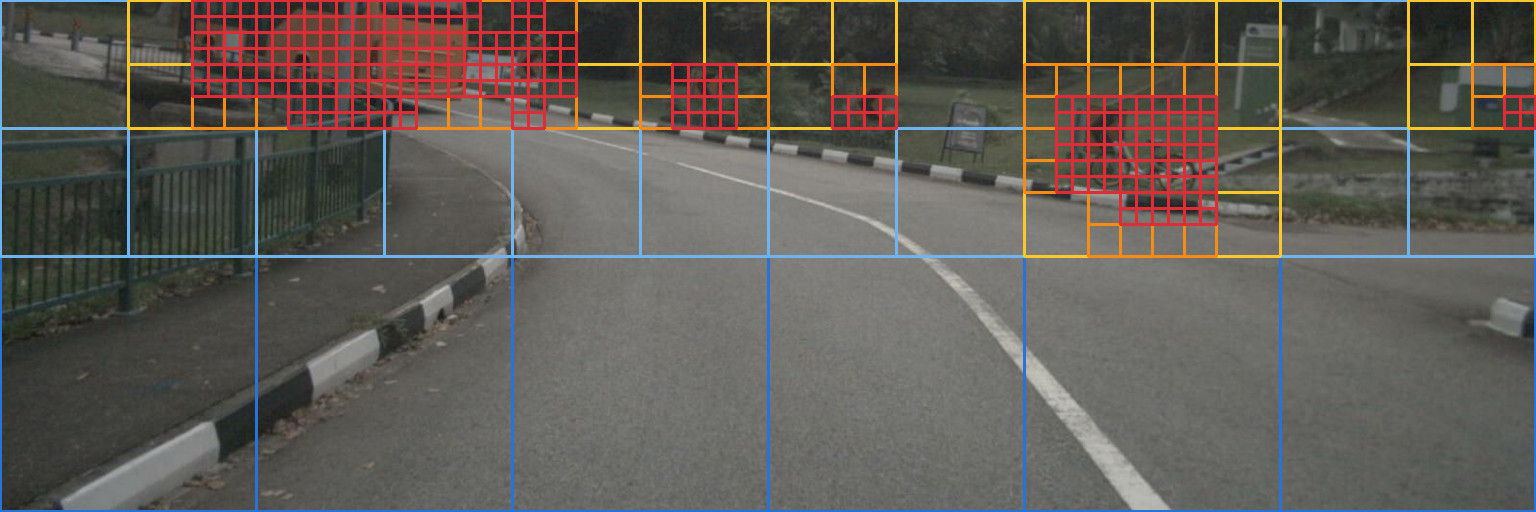,
       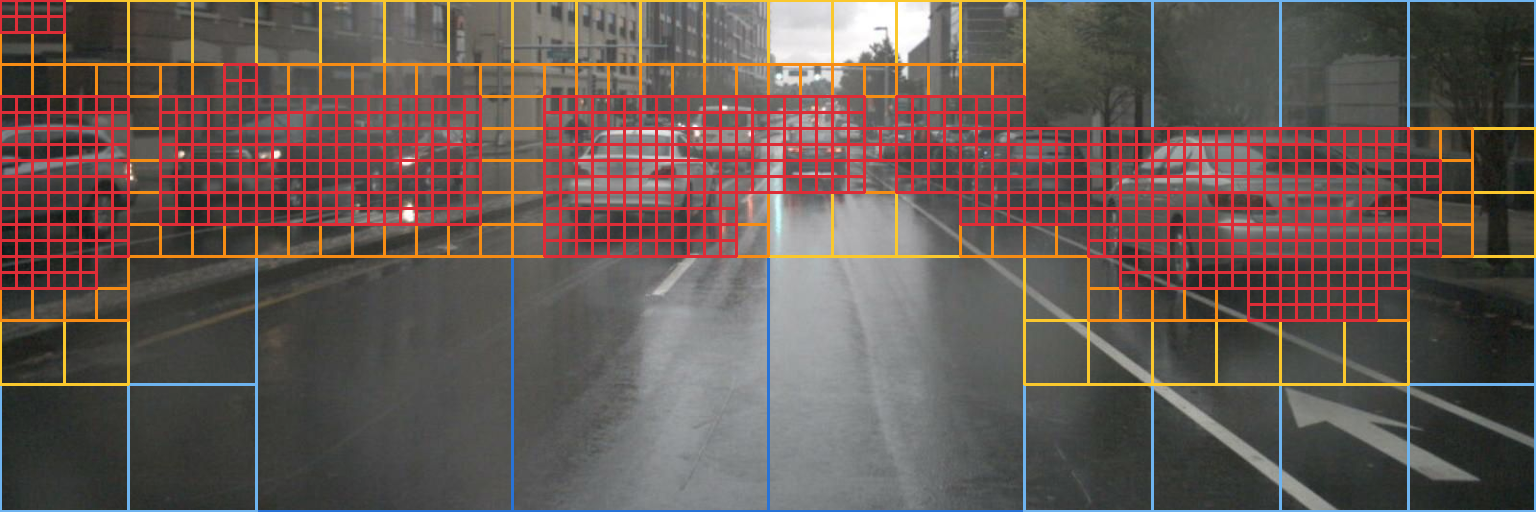,
       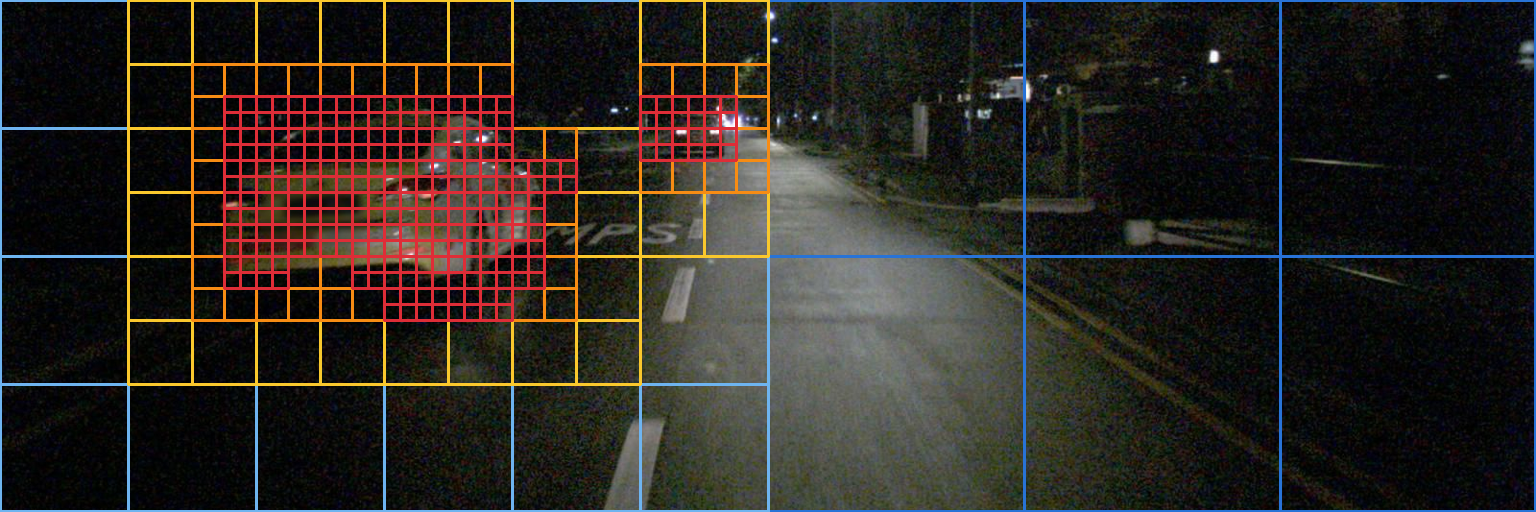,
       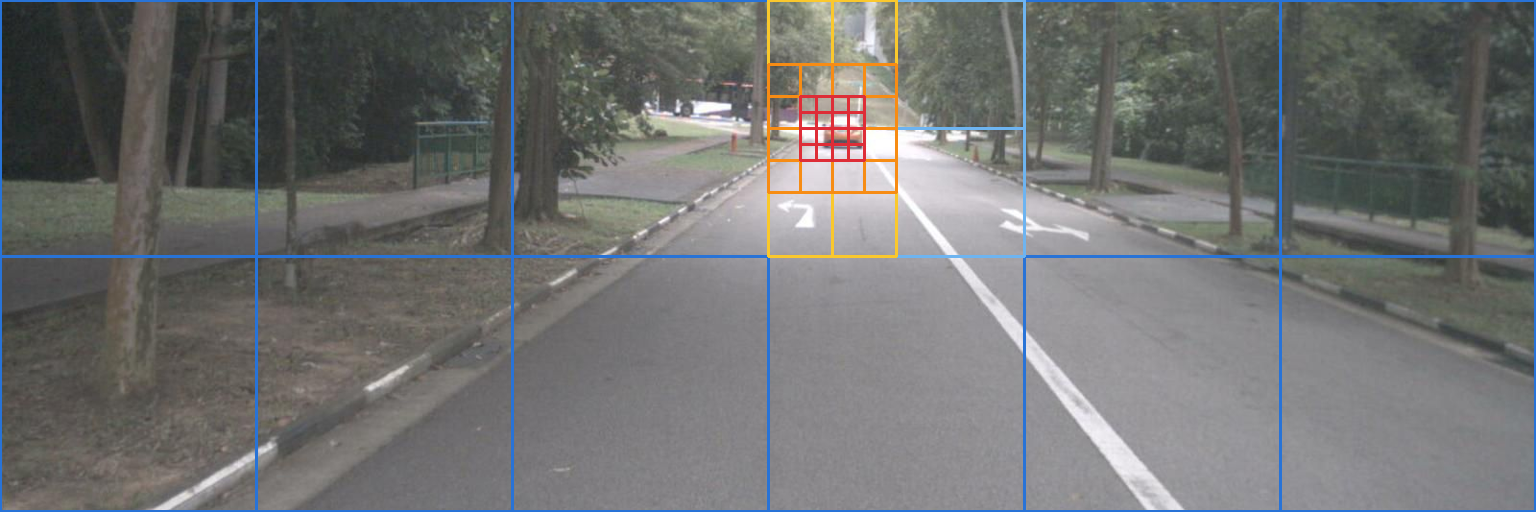,
       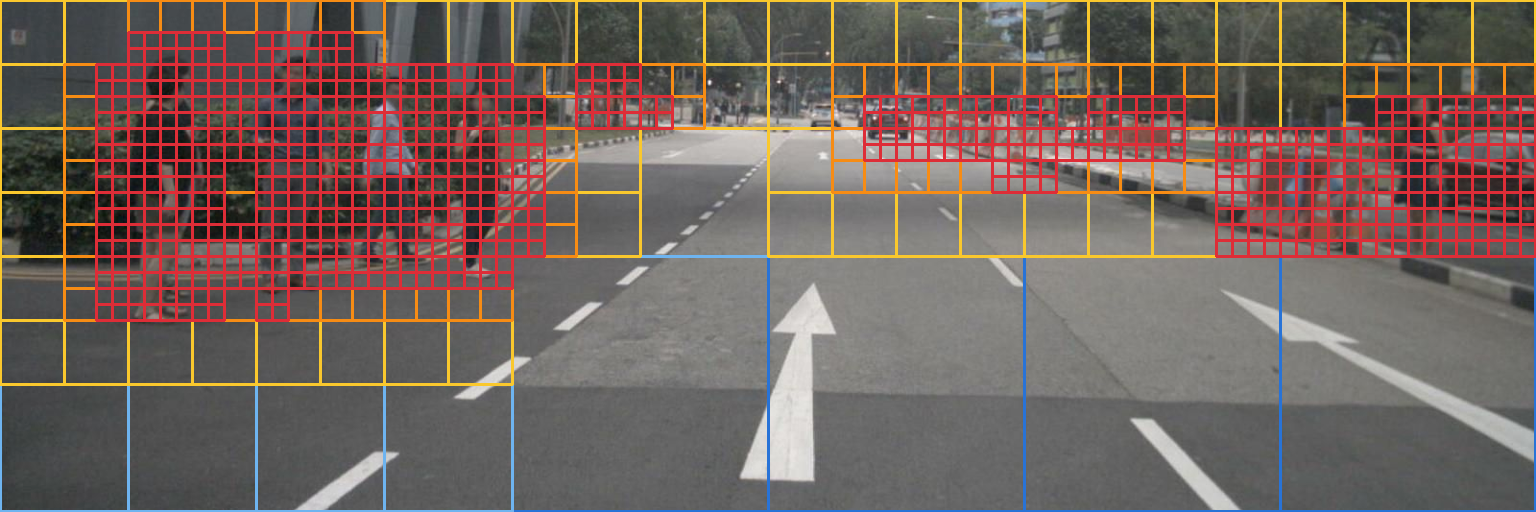}
  \end{minipage}

  \caption{Objectness heatmaps (left) and the quadtree splits they produce (right) on frames from the nuScenes validation set.
  Heatmap colored as in Figure~\ref{fig:intro}, \protect\apheatbar. Leaves colored by level, \apleafkey.}
  \label{fig:qt-heatmap-splits}
\end{figure*}

\noindent{
\cref{fig:qt-heatmap-splits} shows objectness heatmaps and the quadtree splits they produce on frames from the nuScenes validation set.
The heatmap guides the allocation of fine patches to cars, buses, pedestrians, and signs at varying distances.
Road surface, sky, and buildings collapse into coarse leaves.
The number of tokens spent depends on the image content.
An image with a single car receives far fewer tokens than an image with many road users.

\begin{figure*}
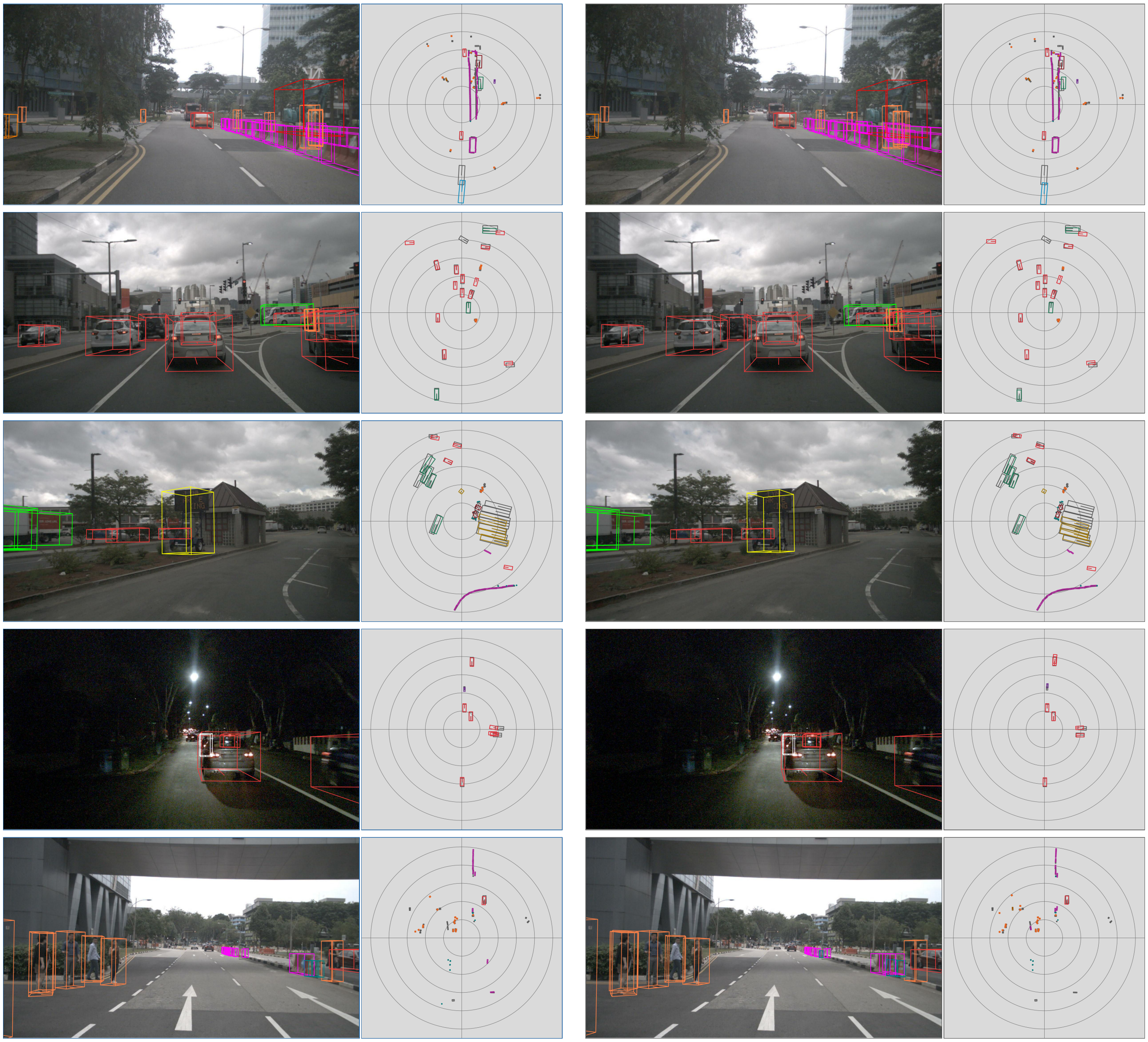

  \centering
  \begin{minipage}[t]{0.49\linewidth}
    \setlength{\apteaserimgw}{\linewidth}
    \apimgpaircolumn{apblue}{apbluebg}{FocusFormer3D (ours)}{Adaptive patch sizes from the objectness heatmap}{figures/images/fig-qual-det/sample_03_idx00245_34cf97ab_CAM_FRONT_AdaPatche,
       figures/images/fig-qual-det/sample_05_idx01051_a79c3482_CAM_FRONT_AdaPatche,
       figures/images/fig-qual-det/sample_06_idx01616_8855fe65_CAM_FRONT_AdaPatche,
       figures/images/fig-qual-det/sample_29_idx05959_e780de70_CAM_FRONT_AdaPatche,
       figures/images/fig-qual-det/sample_04_idx00683_40847c1f_CAM_FRONT_AdaPatche}{_cam_front.png}{_bev.png}
  \end{minipage}
  \hfill
  \begin{minipage}[t]{0.49\linewidth}
    \setlength{\apteaserimgw}{\linewidth}
    \apimgpaircolumn{apgray}{apgraybg}{Sparse4Dv3}{Uniform $p{\times}p$ patch grid}{figures/images/fig-qual-det/sample_03_idx00245_34cf97ab_CAM_FRONT_Sparse4Dv3,
       figures/images/fig-qual-det/sample_05_idx01051_a79c3482_CAM_FRONT_Sparse4Dv3,
       figures/images/fig-qual-det/sample_06_idx01616_8855fe65_CAM_FRONT_Sparse4Dv3,
       figures/images/fig-qual-det/sample_29_idx05959_e780de70_CAM_FRONT_Sparse4Dv3,
       figures/images/fig-qual-det/sample_04_idx00683_40847c1f_CAM_FRONT_Sparse4Dv3}{_cam_front.png}{_bev.png}
  \end{minipage}

  \caption{3D detections of our FocusFormer3D (left) and of the dense Sparse4Dv3 baseline (right) on frames from the nuScenes validation set.
  Each row shows the front camera and the bird's-eye view of the detections from all six cameras (ego vehicle at the center, facing up, and ground truths in gray).
  Boxes are colored by class.}
  \label{fig:qual-det}
\end{figure*}

\cref{fig:qual-det} shows the detection results from FocusFormer3D alongside those from Sparse4Dv3.
As expected based on the results in~\cref{tab:nusc-det}, the results are very similar.}

\end{document}